\documentclass[journal]{IEEEtran}

\RequirePackage{silence}
\usepackage[hidelinks]{hyperref}
\usepackage[cmex10]{amsmath}
\usepackage{amssymb,amsfonts}
\usepackage{dblfloatfix}
\usepackage{graphicx}
\graphicspath{{Figures/}}
\usepackage{booktabs}
\usepackage{siunitx}
\usepackage[numbers,compress]{natbib}
\usepackage{bm,bbm}
\usepackage{algorithm}
\usepackage{algorithmic}
\usepackage{multirow}
\usepackage{makecell}
\usepackage{float}
\usepackage{xcolor}
\newcommand{\rev}[1]{#1}

\usepackage{eso-pic}
\newcommand{\pubref}{\textbf{Ref:} \href{https://doi.org/10.1109/JSTARS.2026.3710845}{\textit{IEEE Journal of Selected Topics in Applied Earth Observations and Remote Sensing (JSTARS)}}, vol. 19, pages 25566--25588, 2026.}
\AddToShipoutPictureFG*{\AtPageUpperLeft{%
  \raisebox{-12mm}[0pt][0pt]{\makebox[\paperwidth]{\footnotesize\pubref}}}}

\begin{document}

\title{SeasonalViT: A Dual-Scale Temporal Transformer for NDVI Forecasting}
\author{Ido~Faran\textsuperscript{1},~\IEEEmembership{Member,~IEEE,} Nathan~S.~Netanyahu\textsuperscript{1,2},~\IEEEmembership{Life~Member,~IEEE,} and~Maxim~Shoshany\textsuperscript{3},~\IEEEmembership{Senior~Member,~IEEE}\\
\textsuperscript{1}Department of Computer Science and Artificial Intelligence, Bar-Ilan University, Ramat-Gan 5290002, Israel\\
\textsuperscript{2}Department of Computer Science, College of Law and Business, Ramat-Gan 5257346, Israel\\
\textsuperscript{3}Faculty of Civil and Environmental Engineering, Technion Israel Institute of Technology, Haifa 3200003, Israel}

\markboth{IEEE Journal of Selected Topics in Applied Earth Observations and Remote Sensing}
{Faran \MakeLowercase{\textit{et al.}}: SeasonalViT: A Dual-Scale Temporal Transformer for NDVI Forecasting}

\maketitle
\thispagestyle{empty}

\begin{abstract}
  Forecasting vegetation dynamics over decades requires learning from both seasonal cycles and long-term trends. Accurate forecasting over such timescales is challenging because ecosystems carry legacy effects of past disturbances, climatic variability, and recovery that shape future vegetation responses. However, existing deep learning methods for satellite image time series operate on short temporal windows of weeks to months. They do not capture the multi-decadal patterns that encode this ecological memory. We present Seasonal Vision Transformer (SeasonalViT), a transformer-based model that processes 140 seasonal Landsat NDVI observations per location, collected over 35 years. The model separates vegetation dynamics into two temporal scales: within-year phenological transitions and across-year trends spanning decades. Rather than predicting absolute NDVI values, it forecasts deviations from the most recent same-season observation. The prediction horizon is flexible, ranging from one season to multiple years. This anchoring reduces sensitivity to differences among the four Landsat sensors. Training combines masked reconstruction pre-training with self-supervised forecasting fine-tuning, requiring no manual annotations. Alongside the model, we introduce Global Seasonal NDVI Archive, a dataset of 250,000 globally distributed locations with seasonal NDVI composites covering 1990--2024 at 30[m] resolution. We evaluate against eight baselines spanning statistical, machine learning, and deep spatiotemporal methods. SeasonalViT achieves the best performance under spatial, temporal, and combined distribution shift. The advantage is greatest for land covers with structured interannual dynamics, such as forests and cropland.
\end{abstract}

\begin{IEEEkeywords}
NDVI Forecasting, Satellite Image Time Series, Self-Supervised Learning, Vision Transformer
\end{IEEEkeywords}

\IEEEpeerreviewmaketitle

\section{Introduction}
\label{sec:introduction}
NDVI is a primary indicator of vegetation photosynthetic activity. Spatially, it maps relative vegetation cover and life-form compositions (trees, shrubs, dwarf-shrubs, herbaceous growth)~\cite{shoshany2002multidate}. Mapping global vegetation by life-form is challenging. Outside the contiguous forest and grassland biomes, trees, shrubs, dwarf-shrubs, and grasses mix spatially~\cite{shoshany2011iterative,chang2023regional}. Published global maps cover forests~\cite{potapov2021forest}, grasslands~\cite{zhang2025grassland}, and shrubland or scrub biomes~\cite{olson2001ecoregions} as separate categories. Vegetation cover and composition are frequently used as indicators of climatic and anthropogenic change~\cite{tucker1979red,pettorelli2005using,zhu2017change}. Short sequences capture phenological transitions and seasonal regrowth and decline. Long-term NDVI records at annual to decadal scales reveal what these short sequences cannot: ecosystem type, ecosystem change, and the ``memory'' through which past fluctuations shape future response~\cite{johnstone2016changing,roitberg2016shrubland,kraft2019memory,wang2022zhalong}. Among the primary applications of long-term NDVI time series are disturbance-recovery cycles~\cite{wang2025disturbance}, greening and browning processes~\cite{yang2019greening}, vulnerability of threatened plants~\cite{matas2022vulnerability}, desertification~\cite{roitberg2024primaryproductivity}, climate change effects~\cite{hasan2025climate}, vegetation trends in tropical mountain ecosystems~\cite{khalefa2024elnino}, and land-use transformations~\cite{benedict2021landuse}.

NDVI forecasting and analysis of deviations between forecasted and actual values carry important regional and global ecological information. Consistent seasonal variations along decadal time series represent the resilience of temporal patterns to natural fluctuations in rainfall and atmospheric conditions. Recovery after fires and droughts depends on genetic pools (seeds) and resources embedded within the deep soil layers during normal fluctuations. Comparisons between forecasts and actual observations allow detection of local changes in plant condition. These changes arise in two ways: when embedded resources cannot compensate for an environmental change, or when life-form composition shifts and alters NDVI levels or their variation. Aggregated over wide regions, such changes may indicate critical environmental processes that need attention. Long-term learning is therefore instrumental for forecasting, early detection, and warning of ecological change.

Realizing this potential requires NDVI archives with temporal depth, seasonal sampling, fine spatial resolution, and an ML-ready format. Decades of satellite observations now offer the temporal depth: Landsat alone provides over 40 years of consistent measurements at 30[m] resolution~\cite{wulder2022fifty}. Extracting the information they encode requires methods that learn temporal patterns across multiple scales, from seasonal cycles to decadal trends.

Self-supervised learning is well suited to this setting, since decades of satellite imagery provide abundant unlabeled data. Training a model to predict vegetation states from historical sequences can produce representations that capture multi-scale temporal patterns without requiring manual annotations.

This requires both architectures that learn from long sequences and datasets with sufficient historical depth. Current deep learning approaches for satellite time series prediction typically focus on short temporal horizons. Earthformer~\cite{gao2022earthformer} operates within short-range horizons (tens of frames) without modeling interannual dependencies. Contextformer~\cite{benson2024contextformer} processes only 50 days of input to predict up to 100 days. These architectures are designed for sub-annual horizons and do not address interannual variability or decadal trends.

Recent foundation models access longer archives but process only brief temporal windows during training. For example, Prithvi-EO-2.0~\cite{jakubik2024prithvi} draws from seven years of data yet processes just four timesteps per sample. SatMAE~\cite{cong2022satmae} encodes temporal position as metadata rather than learning from extended sequences. These architectural choices limit the model's ability to learn long-range temporal dependencies within the input sequence.

These limitations become critical for vegetation forecasting, where relevant dynamics span timescales from seasonal to multi-decadal. Standard attention mechanisms treat all temporal positions uniformly, with no separation between seasonal, interannual, and decadal scales. This becomes problematic when seasonal amplitude varies across years or when abrupt disturbances interrupt gradual trends. The model cannot distinguish whether a low summer NDVI reflects normal inter-annual variability or the onset of ecosystem degradation.

Dataset availability poses a parallel challenge for long-term vegetation prediction. EarthNet2021~\cite{requena2021earthnet2021} and GreenEarthNet~\cite{benson2024contextformer} both use approximately 50 days of input to predict up to 100 days. GEO-Bench~\cite{lacoste2023geobench} focuses on classification, not temporal forecasting. SSL4EO-L~\cite{stewart2023ssl4eo} provides 250,000 locations across multiple Landsat sensors for self-supervised pre-training, but samples only four seasonal snapshots from three disjoint 2-year windows (2001-2002, 2009-2010, 2021-2022). Thus, no existing dataset exploits Landsat's full temporal depth for characterizing long-term vegetation dynamics.

To address these limitations, we present Seasonal Vision Transformer (SeasonalViT)\footnote{SeasonalViT code and GloSeaN dataset are available at: \url{https://github.com/FaranIdo/SeasonalViT}.}, a transformer architecture for long-term NDVI forecasting from multi-decadal seasonal sequences. The model processes extended temporal records at each location, learning both phenological cycles and decadal trends in a single forward pass.

The architecture employs a dual-scale temporal transformer. One branch models within-year dynamics by attending across seasons. The other captures multi-decadal patterns by comparing equivalent seasons across years. Cross-attention fusion integrates both pathways, allowing the model to distinguish short-term anomalies from gradual ecosystem shifts. For forecasting, an observation-anchored decoder conditions on the most recent equivalent-season observation and predicts deviations rather than absolute values. Training proceeds through two self-supervised stages. Pre-training reconstructs randomly masked timesteps at two levels: individual timesteps and extended temporal blocks. Fine-tuning then optimizes variable-horizon forecasting.

In addition to the proposed model, we introduce Global Seasonal NDVI Archive (GloSeaN), a dataset spanning 1990--2024 across 250,000 globally distributed locations sampled from SSL4EO-L \cite{stewart2023ssl4eo} at 30[m] resolution. Each location comprises 140 timesteps (four seasons per year over 35 years). Each seasonal composite is the per-pixel median of all cloud-free Landsat scenes within a 90-day window centered on the astronomical season boundary. Cross-sensor calibration via Landsat Collection 2 ensures radiometric consistency across four sensor generations.

Following our recent work~\cite{faran2025selfsupervised, faran2025spatio, faran2026spatiotemporal}, the main contributions of this paper are as follows:

(1) Introduce GloSeaN, the first dataset designed for learning multi-decadal vegetation dynamics. It includes 35 years of seasonal NDVI observations from 250,000 globally distributed locations and four generations of Landsat sensors.

(2) Present a dual-scale temporal transformer with separate pathways for phenological cycles and decadal trends. This design helps isolate long-term vegetation change from the dominant seasonal signal.

(3) Propose an observation-anchored decoder that predicts changes relative to the most recent same-season observation. This approach bounds the prediction target and avoids error accumulation in multi-year forecasts.

(4) Evaluate the model under spatial, temporal, and spatiotemporal distribution shifts. The evaluation covers seasonal patterns, land-cover types, forecast horizons, robustness, and ablation studies. The model consistently outperforms eight baselines from non-ML, classical machine-learning, and deep-learning methods.

\section{Related Work}\label{sec:related_work}

\subsection{Classical Methods for Vegetation Time Series}

Statistical methods such as ARIMA and SARIMA model NDVI as univariate per-pixel time series~\cite{fernandez2011arima}, but assume stationarity and require per-pixel parameter tuning that does not scale to large archives~\cite{cui2020forecasting, xiao2011sarima}. For multi-decadal Landsat analysis, methods such as BFAST~\cite{verbesselt2010detecting}, LandTrendr~\cite{kennedy2010landtrendr}, CCDC~\cite{zhu2014ccdc}, and TIMESAT~\cite{jonsson2004timesat} detect breakpoints or extract phenological parameters from per-pixel time series. These approaches target change detection and phenological characterization rather than spatially explicit forecasting of future vegetation state.

\subsection{Recurrent Models for Satellite Image Time Series}

Recurrent architectures were the first deep learning methods applied to spatiotemporal prediction from satellite imagery. ConvLSTM~\cite{shi2015convlstm} replaces the fully connected operations in LSTM~\cite{hochreiter1997lstm} with convolutions, enabling joint spatial and temporal feature learning. PredRNN~\cite{wang2017predrnn} adds spatiotemporal memory flow between layers, and subsequent variants improve gradient flow and long-term pattern separation~\cite{wang2018predrnn++, wang2022predrnnv2}. These architectures process spatial sequences end-to-end but were designed for short video prediction (10 to 20 frames).

\subsection{Transformer Models for Earth Observation Data}

Transformer architectures have been applied to a range of remote sensing tasks. VISIONARY~\cite{dixit2025visionary} introduces a spatial-spectral cubic transformer for hyperspectral image denoising, using global feature attention to capture correlations across spatial locations and spectral bands within and between scenes. FUMESNet~\cite{dixit2026fumesnet} integrates spatial-frequency attention with channel-wise filtering for methane plume segmentation from hyperspectral imagery. These methods exploit the dense autocorrelation present within hyperspectral cubes, where neighboring pixels and adjacent bands are highly correlated. Their designs target per-scene spatial-spectral structure rather than temporal dynamics across acquisitions.

Earthformer~\cite{gao2022earthformer} decomposes spatiotemporal volumes into local cuboids with attention computed within each, using global vectors for inter-cuboid communication. TAU~\cite{tan2023tau} factorizes processing into separate spatial and temporal components, with temporal attention replacing convolutions for long-range dependency modeling. U-TAE~\cite{garnot2021utae} introduces a lightweight temporal attention encoder over Sentinel-2 sequences for panoptic segmentation. TSViT~\cite{tarasiou2023tsvit} applies a vision transformer with factorized space-time attention to crop classification. All four apply a single temporal attention mechanism uniformly across all timesteps and operate on short windows (tens of frames within a single growing season), without distinguishing seasonal recurrence from interannual change. Vegetation time series, however, contain two interleaved temporal scales: phenological cycles that repeat within each year and climatological trends that emerge across decades. These scales interact, for example, when drought alters the timing or amplitude of seasonal green-up. An architecture that treats all timesteps identically must discover this scale separation implicitly.

\subsection{Foundation Models for Earth Observation}

Self-supervised pre-training on large satellite archives has produced foundation models for Earth observation. SatMAE~\cite{cong2022satmae} adapts masked autoencoders to satellite imagery with independent masking across timesteps and grouped spectral band encodings. SatMAE++~\cite{noman2024satmae++} extends this with multi-scale reconstruction. Both models process three to five timesteps per sample, representing time through learned date embeddings rather than processing extended temporal sequences.

Recent foundation models incorporate temporal structure more explicitly. Prithvi-EO-2.0~\cite{jakubik2024prithvi} treats space and time as a unified 3D structure and encodes acquisition dates as model inputs, but processes only four timesteps per sample despite accessing seven years of data. TiMo~\cite{qin2025timo} jointly applies spatial and temporal attention to ten timesteps spanning five years. It relies on the fact that satellite images remain spatially aligned, unlike video frames in which objects may move. Presto~\cite{tseng2023presto} operates on pixel-level time series, not image patches, processing 12 monthly composites per location.

Multi-modal approaches such as Galileo~\cite{tseng2025galileo} and SkySense++~\cite{wu2025skysense} fuse optical, SAR, and elevation data within unified architectures. AlphaEarth Foundations~\cite{brown2025alphaearth} provides precomputed global embeddings from a time-continuous embedding field model. TESSERA~\cite{feng2025tessera} handles irregular satellite time series through sparse random temporal sampling that enforces robustness to missing observations. These global embedding approaches cover only the recent decade (2017--2024) at annual resolution, limiting their ability to capture multi-decadal trends or sub-annual phenological patterns.

\subsection{Vegetation Forecasting and NDVI Prediction}

Deep learning methods have improved over statistical approaches for vegetation index prediction~\cite{ferchichi2022forecasting, miller2024deep}. ConvLSTM~\cite{shi2015convlstm} has been applied to NDVI forecasting~\cite{ahmad2023convlstm}, Earth surface prediction~\cite{diaconu2022understanding, pellicervalero2025explainable}, and drought response modeling~\cite{kladny2024enhanced}. Most studies focus on prediction horizons of weeks to months, not multi-year forecasting.

Contextformer~\cite{benson2024contextformer} introduced a multi-modal transformer for vegetation forecasting along with the GreenEarthNet dataset. The model combines satellite observations, meteorological data, and elevation and processes them patchwise to reduce memory use. Its central design choice is delta prediction, i.e., forecasting deviations from the last cloud-free observation rather than absolute values. However, Contextformer captures seasonality only implicitly through sinusoidal encodings and weather covariates, and operates on ten input timesteps within a single growing season. Also, it does not address multi-decadal trends.

\subsection{Summary and Research Gap}

The methods reviewed above share a common constraint when applied to long-term vegetation forecasting. Classical per-pixel methods, e.g., BFAST, LandTrendr, and CCDC, process multi-decadal Landsat archives but operate independently at each pixel and target change detection rather than spatial prediction. Deep spatiotemporal architectures, e.g., ConvLSTM, PredRNN, and Earthformer, produce spatial predictions but process short sequences of dozens of frames, whereas foundation models access longer archives but compress temporal information into a handful of timesteps during training. No existing deep learning approach combines multi-decadal temporal depth, separation of seasonal and interannual dynamics, and full-resolution spatial prediction.

Beyond sequence length, existing temporal transformers treat all timesteps through a single attention mechanism. This uniform treatment conflates two distinct temporal scales: seasonal cycles that repeat annually and interannual trends that emerge over decades. A low summer NDVI may reflect normal phenological variation or the onset of long-term degradation. Without explicit scale separation, the model must infer this distinction directly from the training data.

SeasonalViT addresses this gap through three design choices: dual-scale temporal modeling that separates seasonal and trend pathways; an observation-anchored decoder that predicts deviations from the most recent same-season observation, focusing the target on interannual change; and a temporal architecture tailored to vegetation dynamics rather than generic sequence modeling. These choices enable long-range temporal learning without sacrificing computational efficiency.

\section{Methodology}
\label{sec:methodology}

\subsection{Problem Formulation}
\label{sec:problem_formulation}

We address vegetation forecasting from multi-decadal satellite imagery. The dataset comprises 250,000 globally distributed locations, each providing a temporal sequence of NDVI images. For each location, the input is a spatiotemporal image sequence and the output is a predicted NDVI image for a specified future timestep.

Let $\mathbf{X} \in \mathbb{R}^{T \times H \times W}$ denote the observed NDVI image sequence for a single location, where $T$ is the number of timesteps and each $\mathbf{X}_t \in \mathbb{R}^{H \times W}$ is a spatial raster. Each timestep $t \in \{0, 1, \ldots, T-1\}$ corresponds to a seasonal observation indexed by year $y_t \in \{0, 1, \ldots, Y-1\}$ and season $s_t \in \{0, 1, 2, 3\}$, representing spring, summer, fall, and winter respectively:
\begin{equation}
t = y_t \cdot S + s_t
\end{equation}
where $S = 4$ is the number of seasons per year. In our dataset, $Y = 35$ years (1990--2024), yielding $T = 140$ seasonal images. Each image tile has dimensions $264 \times 264$ pixels at 30[m] resolution, covering approximately 7.9[km] $\times$ 7.9[km]. The model center-crops each tile to $H = W = 256$ pixels for compatibility with the spatial encoder (Section~\ref{subsec:setup}). Evaluation metrics are computed on the cropped $256 \times 256$ region.

Geographic location is specified by coordinates $(\phi, \lambda)$ where $\phi \in [-90, 90]$ denotes latitude and $\lambda \in [-180, 180]$ denotes longitude, both in degrees. The complete input for a single sample is:
\begin{equation}
\mathcal{I} = \left( \mathbf{X}, \{(y_t, s_t)\}_{t=0}^{T-1}, \phi, \lambda \right)
\end{equation}

Given a historical image sequence, the goal is to predict an NDVI image $\hat{\mathbf{X}} \in \mathbb{R}^{H \times W}$ for a target timestep specified by year $y^*$ and season $s^*$:
\begin{equation}
\hat{\mathbf{X}} = f\left( \mathbf{X}, \{(y_t, s_t)\}_{t=0}^{T-1}, \phi, \lambda, y^*, s^* \right)
\end{equation}
where $f$ denotes the learned model. The target conditioning $(y^*, s^*)$ allows a single model to predict any future timestep in one forward pass, avoiding the error accumulation inherent in autoregressive approaches that require repeated model activations.

The model parameters are learned by minimizing a reconstruction loss over valid pixels (excluding pixels corrupted by cloud cover, sensor failures, or atmospheric interference), averaged across all training samples:

\begin{equation}
\theta^* = \arg\min_\theta \, \mathbb{E} \left[ \frac{1}{|\mathcal{V}|} \sum_{i \in \mathcal{V}} \ell\left( \hat{\mathbf{X}}_i, \mathbf{X}^*_i \right)
\right]
\end{equation}
where $\mathcal{V} \subset \{1, \ldots, H \times W\}$ denotes the set of valid pixels in the target image $\mathbf{X}^*$. The specific loss functions used during pre-training and fine-tuning are defined in Sections~\ref{sec:pretraining} and~\ref{sec:finetuning}.

\subsection{SeasonalViT Overview}
\label{sec:overview}
\begin{figure*}[t]
  \centering
  \makebox[\textwidth][c]{%
    \includegraphics[height=1\textheight, width=\textwidth, keepaspectratio]{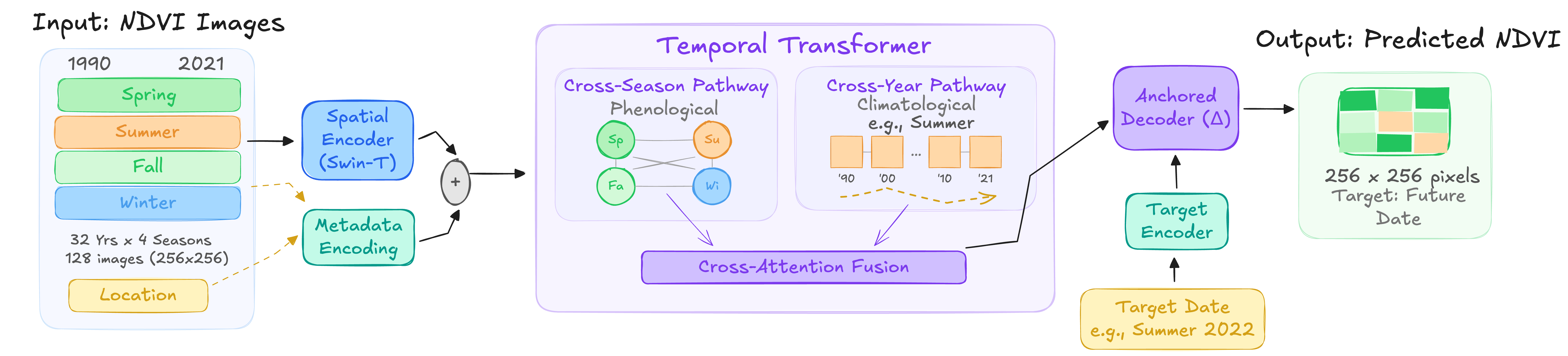}%
  }
  \caption{Overview of the proposed SeasonalViT architecture.}
  \label{fig:architecture}
\end{figure*}

Seasonal Vision Transformer (SeasonalViT) addresses three key challenges in modeling multi-decadal vegetation dynamics: efficiently processing long image sequences, disentangling phenological cycles from long-term trends, and generating predictions that preserve fine spatial detail. As illustrated in Fig.~\ref{fig:architecture}, these challenges are addressed through a hierarchical architecture with specialized components.

The first component is a hierarchical spatial encoder based on the Swin Transformer. Processing long temporal sequences of full-resolution images simultaneously is computationally prohibitive. We therefore compress each timestep independently into a grid of spatial tokens using windowed self-attention. This compression reduces computational cost while preserving spatial relationships within each image. Geographic, temporal, and sensor encodings are then added to these spatial representations. These encodings allow identical NDVI patterns to be interpreted differently depending on hemisphere, Landsat sensor generation, and season.

The second component addresses temporal modeling. Vegetation dynamics operate on two distinct scales: phenological cycles repeat annually while climate-driven trends emerge over decades. Standard transformers treat all timesteps uniformly, leaving the model to learn scale separation implicitly. Our dual-scale temporal transformer instead provides separate pathways for each scale. A phenological pathway attends across the four seasons within each year, learning annual transitions such as green-up and senescence. A climatological pathway attends across the same season in different years, learning how seasonal baselines shift over decades due to climate variability and land-use change. Cross-attention fuses these complementary views, allowing the model to relate past conditions to current vegetation state.

The third component is an observation-anchored decoder for prediction. Directly predicting absolute NDVI values would require reconstructing fine spatial detail from coarse temporal features. We simplify this task by anchoring predictions to the most recent same-season observation. The decoder predicts only a smooth deviation field at reduced resolution, which is then upsampled and added to the anchor. Because NDVI values for the same season are highly correlated across consecutive years, these deviations are typically small. The anchor observation supplies the high-resolution spatial detail, while the learned delta captures inter-annual changes.

Training proceeds in two self-supervised stages. Masked reconstruction pre-training teaches relationships between patches and timesteps. Forecasting fine-tuning then learns to predict future NDVI from the temporal embeddings. The following subsections detail each component.

\subsection{Hierarchical Spatial Encoder}
\label{sec:spatial_encoder}

We use the Tiny variant of the Swin Transformer V2 (Swin-T)~\cite{liu2022swinv2} as our spatial encoder. Unlike standard vision transformers that compute global self-attention across all image patches, Swin partitions the image into non-overlapping windows and computes attention only within each window. Alternating layers shift the window boundaries, allowing information to propagate across the entire image while maintaining linear complexity in image size.

This windowed attention aligns naturally with the structure of satellite imagery. At Landsat's 30[m] resolution, nearby pixels often belong to the same land cover unit. An agricultural field spans tens of pixels; a forest patch covers hundreds. Pixels within a local window share strong semantic context and benefit from dense interaction. Distant pixels, separated by field boundaries or landscape features, require less direct attention but can communicate through the shifted window mechanism across multiple layers.

Swin processes images hierarchically through multiple stages. Each stage applies transformer blocks followed by patch merging, which groups neighboring patches and projects them to higher dimension. This progressive downsampling mirrors the multi-scale nature of landscapes: early layers capture fine-grained features such as canopy texture and field edges, while later layers represent broader patterns like forest extent and land cover boundaries. The encoder transforms an input image of size $H \times W$ into $N$ spatial tokens of dimension $D$, where each token represents a local region of the original image.

We initialize the encoder from ImageNet pre-trained weights. Since Swin expects three-channel RGB input, we add a learned $1 \times 1$ convolution that projects single-channel NDVI to three channels, initialized to approximately match the pre-training distribution. For a batch of $B$ samples with $T$ timesteps, we process all $B \cdot T$ images through the encoder and reshape the output to $\mathbb{R}^{B \times T \times N \times D}$.

\subsection{Positional and Contextual Encodings}
\label{sec:encodings}

Identical NDVI values carry different meaning depending on when and where they were observed. A value of 0.6 in winter indicates evergreen vegetation; the same value in summer reflects seasonal peak growth. We encode this context through temporal and geographic encodings that are added to the spatial features before entering the temporal transformer.

\textbf{Temporal Encoding:} Following our recent work on date-aware encodings for satellite imagery~\cite{faran2025selfsupervised,faran2025spatio,faran2026spatiotemporal}, we combine five components: a learned season embedding capturing the distinct characteristics of each season; a sensor era embedding accounting for radiometric differences across the four Landsat sensors spanning our 35-year record; a cyclical encoding placing seasons on a unit circle so adjacent seasons are nearby and opposite seasons are maximally separated~\cite{faran2025spatio}; multi-frequency sinusoidal year encoding capturing patterns from inter-annual to multi-decadal scales; and standard sequence position encoding providing absolute temporal ordering. All components are concatenated and projected to dimension $D$.

\textbf{Location Encoding:} Geographic position affects both phenological timing and vegetation potential. Spring green-up occurs in March in the southern USA but May in Canada. We encode location using 3D Cartesian coordinates on the unit sphere, avoiding discontinuities at poles and the date line. An MLP projects these coordinates to dimension $D$, with a separate hemisphere embedding to capture inverted seasonal patterns between northern and southern hemispheres.

\subsection{Dual-Scale Temporal Transformer}
\label{sec:temporal_transformer}

\begin{figure*}[!t]
  \centering
  \includegraphics[width=0.7\textwidth]{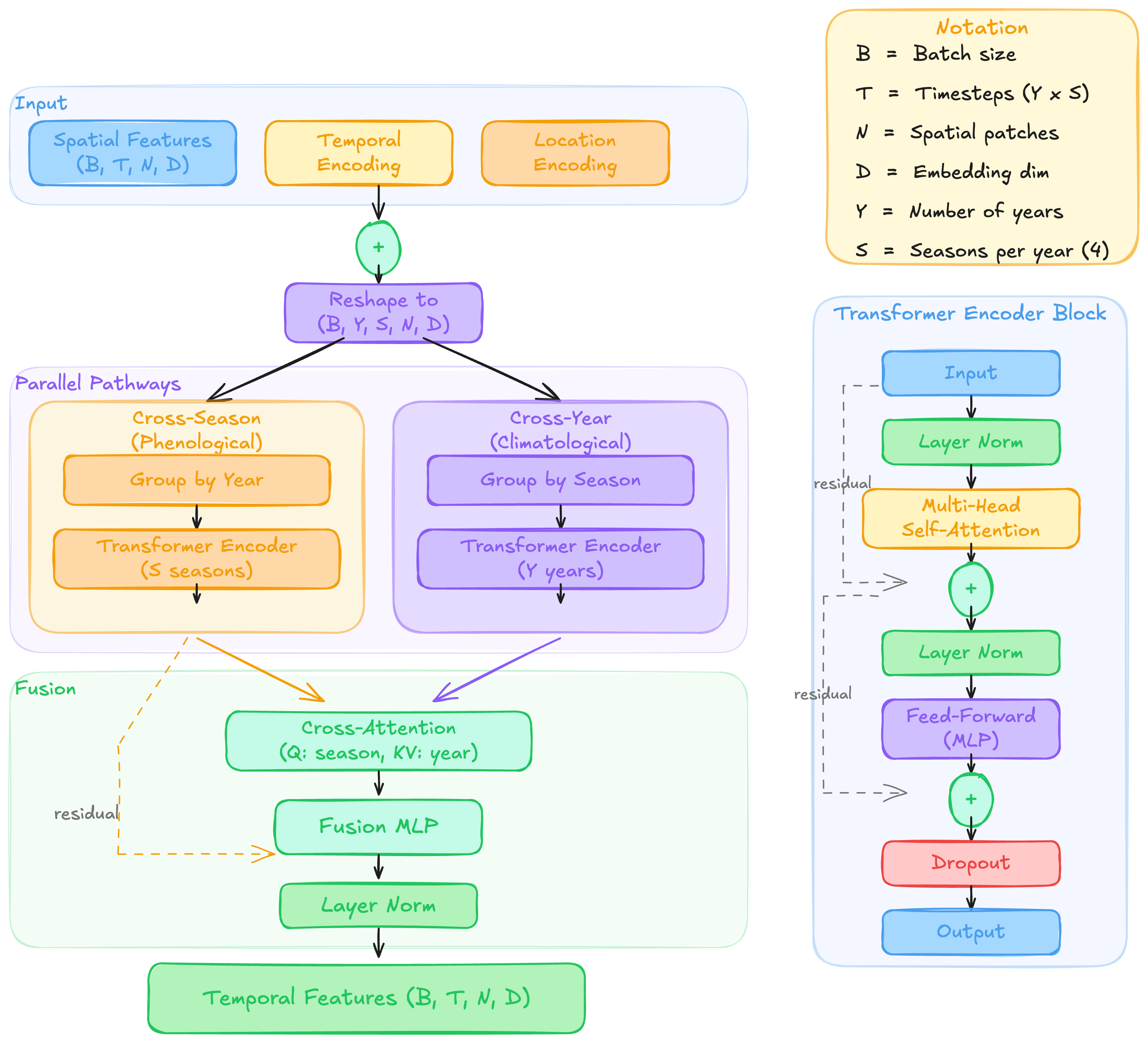}
  \caption{Dual-Scale Temporal Transformer architecture. Cross-season and cross-year pathways model phenological and climatological patterns in parallel, fused via cross-attention. The Transformer Encoder Block detail is shown on the right.}
  \label{fig:dual_scale}
\end{figure*}

Vegetation dynamics unfold at two characteristic timescales. Within each year, plants follow a phenological cycle: dormancy in winter, growth in spring, peak productivity in summer, and senescence in fall. Across years, baseline vegetation levels shift due to climate trends, land-use change, and disturbance events. We design separate transformer pathways to model each scale, as shown in Fig.~\ref{fig:dual_scale}.

\textbf{Cross-Season Pathway:} This pathway models within-year phenological transitions using a transformer encoder applied over the four seasons within each year. A spring observation attends to the preceding winter and following summer, allowing the model to capture green-up dynamics and senescence transitions. The transformer processes each year independently, so computation parallelizes across all years and spatial patches.

\textbf{Cross-Year Pathway:} This pathway models long-term trends by applying self-attention over all years within each season. For instance, a summer 2020 observation attends to all previous summers, capturing how seasonal baselines evolve over decades due to climate change or land-use transitions.

\textbf{Pathway Fusion:} The two pathways capture complementary information: the phenological pathway encodes where a timestep falls within its annual cycle, while the climatological pathway encodes how that season compares to historical norms. We fuse them using cross-attention, where phenological representations query climatological context. The cross-attention output is concatenated with the original phenological features and passed through an MLP, followed by a residual connection to the phenological pathway. This preserves the phenological structure while incorporating long-term trends.

\subsection{Observation-Anchored Decoder}
\label{sec:decoder}

\begin{figure*}[!t]
  \centering
  \includegraphics[width=0.7\textwidth]{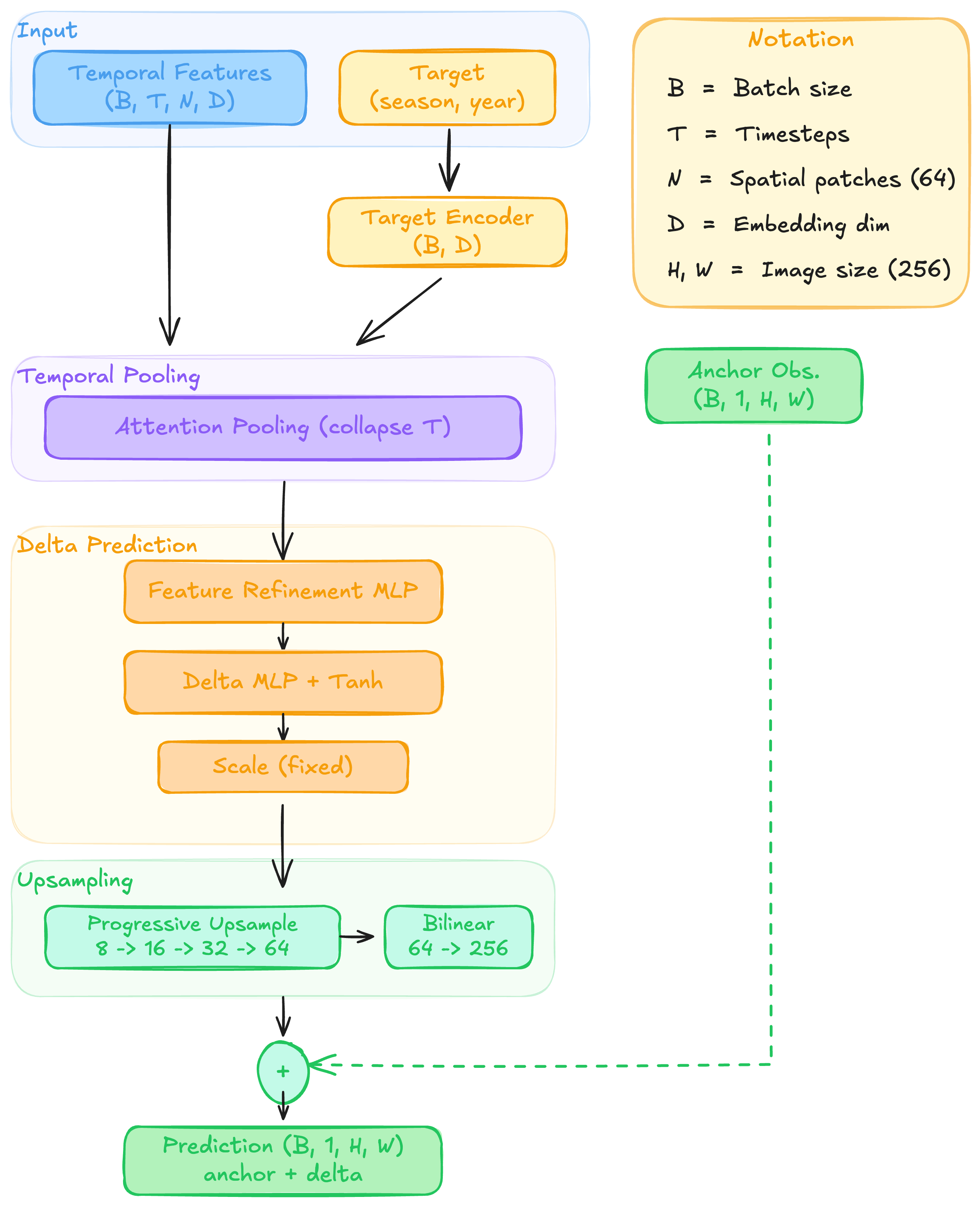}
  \caption{Observation-Anchored Decoder architecture. Temporal features are pooled via target-conditioned attention, then processed through a delta prediction pipeline with bounded output. The predicted delta is progressively upsampled and added to the same-season anchor observation to produce the final NDVI prediction.}
  \label{fig:decoder}
\end{figure*}

Multi-year forecasting from seasonal sequences creates two challenges for the decoder. First, the temporal transformer produces coarse feature vectors, yet the output must reconstruct full-resolution spatial detail. Second, predictions that span multiple years must remain stable without compounding errors across the forecast horizon. We address both by predicting deviations from an anchor observation rather than absolute NDVI values, following the delta-prediction principle introduced by Contextformer~\cite{benson2024contextformer}. Where they anchor to the immediately preceding timestep, we anchor to the most recent same-season observation. Vegetation within a phenological phase is more predictable than across phases: a forest's summer NDVI correlates more strongly with last summer than with the preceding spring. Fig.~\ref{fig:decoder} illustrates the decoder architecture.

Given a target season $s^*$, the anchor timestep is $t_a = \max\{t : s_t = s^* \text{ and } t < T\}$, identifying the most recent observation sharing the same phenological phase. The final prediction combines the anchor observation with a learned residual:
\begin{equation}
\hat{\mathbf{X}} = \mathbf{X}_{t_a} + \boldsymbol{\Delta}
\end{equation}
where $\mathbf{X}_{t_a} \in \mathbb{R}^{H \times W}$ is the anchor image and $\boldsymbol{\Delta} \in \mathbb{R}^{H \times W}$ is the predicted delta map, learned from pooled temporal features conditioned on the target $(y^*, s^*)$.

\textbf{Anchor Benefits:} The anchor supplies high-resolution spatial detail including edges, texture, and land cover boundaries, so the predicted delta need only capture smooth temporal changes. Deltas are bounded, with typical year-over-year changes being small relative to the full NDVI range. During evaluation, the anchor is a real observation rather than a model prediction, avoiding error accumulation.

\textbf{Variable-Horizon Prediction:} Inspired by metadata conditioning in generative models~\cite{diffusionsat2024}, the decoder accepts a target encoding that specifies which future timestep to predict. This supports forecast horizons from one season to multiple years. A target-conditioned attention mechanism pools transformer encoder features across all historical timesteps, with learned attention weights revealing which observations are most relevant for each prediction.

\textbf{Output Generation:} The pooled features pass through an MLP to produce per-patch deltas, which are progressively upsampled through learned transposed convolution blocks to intermediate resolution and then bilinearly interpolated to full resolution before being added to the anchor observation. A bounded activation ensures that predictions remain in the valid NDVI range of $[-1, 1]$. The final output is a single-channel NDVI prediction map at the original spatial resolution, combining the high-frequency spatial structure from the anchor with the learned temporal delta.

\subsection{Self-Supervised Pre-training}
\label{sec:pretraining}

\begin{figure*}[!t]
  \centering
  \includegraphics[width=0.7\textwidth]{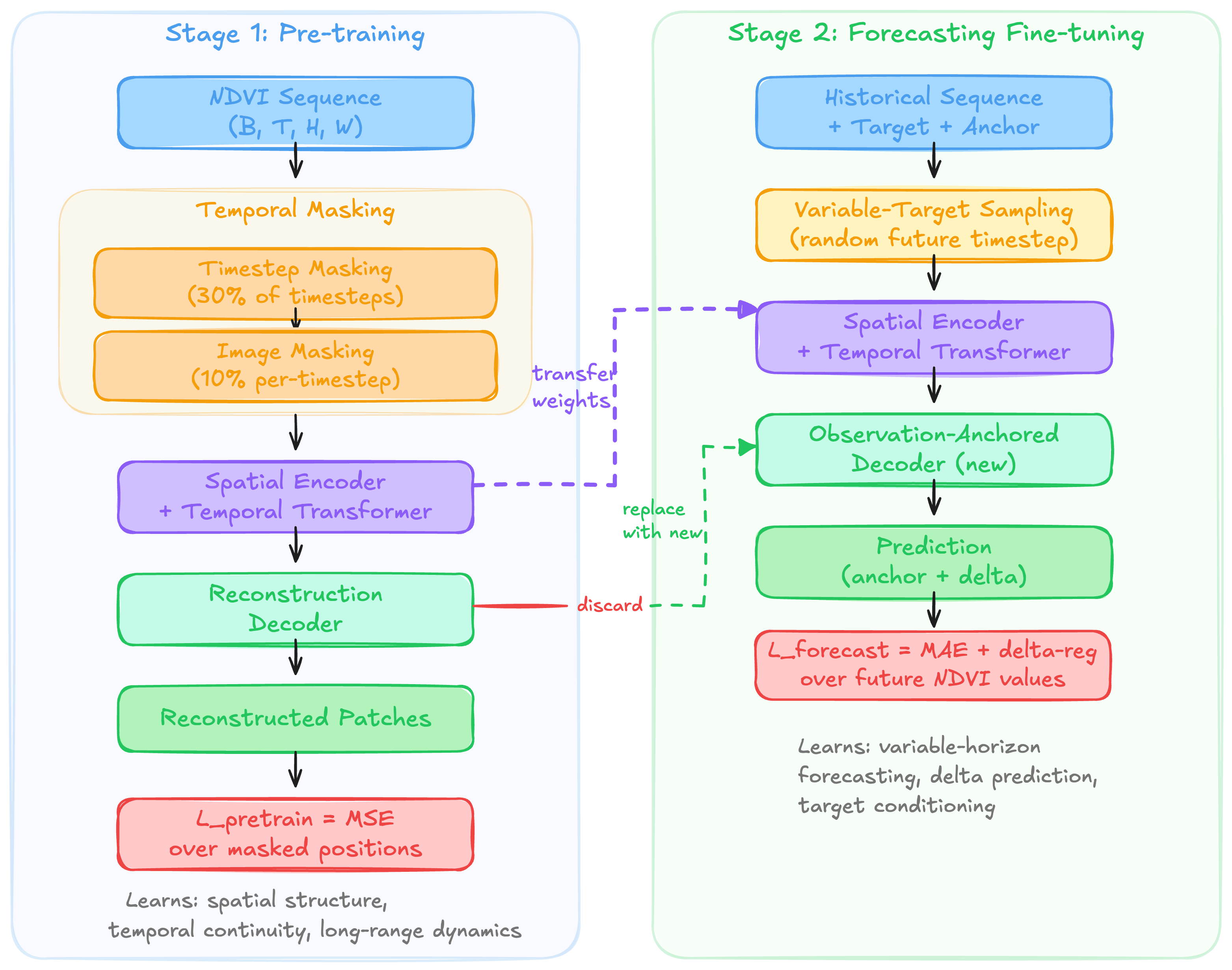}
  \caption{Two-stage self-supervised training pipeline. Left: pre-training learns spatiotemporal representations through temporal masking at timestep and image levels. Right: forecasting fine-tuning with variable-target sampling and observation-anchored prediction. Encoder weights transfer from pre-training. The reconstruction decoder is replaced with the forecasting decoder.}
  \label{fig:training_stages}
\end{figure*}

The model learns spatiotemporal representations through masked reconstruction before fine-tuning for forecasting, as illustrated in Fig.~\ref{fig:training_stages} (left). To fit 256$\times$256 images into GPU memory, each forward pass randomly samples 12 complete years (48 timesteps) from the full 35-year sequence instead of processing all 140 timesteps. This temporal subsampling acts as a form of data augmentation: different subsets of the temporal record appear in each epoch, exposing the model to varied temporal contexts. We mask the sampled input at two temporal levels, each teaching the model different aspects of vegetation dynamics.

\textbf{Temporal Masking:} We randomly select 30\% of timesteps and mask each one entirely, removing all spatial patches at that time point. The model must then interpolate across temporal gaps using observations from before and after the masked period. This simulates real-world data gaps from cloud cover and sensor failures. The training objective forces the model to learn temporal continuity: that summer 2015 vegetation should be predictable from spring 2015 and fall 2015. Seasonal transitions thus serve as direct learning signals.

\textbf{Image Masking:} Each remaining visible timestep is independently masked with 10\% probability. This second level increases the total masking ratio beyond the fixed 30\% and introduces variability across batches. When multiple consecutive timesteps are masked, the model must extrapolate from more distant observations rather than interpolating from nearby context, encouraging long-range temporal reasoning.

The two masking levels create a curriculum of increasing difficulty. Temporal masking teaches short-range interpolation. Image masking teaches long-range temporal patterns. Together, they produce encoder representations that capture both spatial structure and multi-year dynamics. The pre-training objective minimizes reconstruction error over masked positions:
\begin{equation}
    \mathcal{L}_{\text{pretrain}} = \frac{1}{|\mathcal{M}|} \sum_{i \in \mathcal{M}} \left\| \hat{\mathbf{p}}_i - \frac{\mathbf{p}_i - \mu_i}{\sigma_i} \right\|_2^2
\end{equation}
where $\mathcal{M}$ is the set of masked patches, $\hat{\mathbf{p}}_i$ and $\mathbf{p}_i$ are the predicted and ground-truth pixel values for patch $i$, respectively, and $\mu_i$, $\sigma_i$ are the mean and standard deviation of patch $i$. Following the Masked Autoencoder approach~\cite{he2022mae}, this per-patch normalization ensures that the model learns relative spatial patterns rather than absolute NDVI values. Visible patches provide context but do not contribute to the gradient. Positions containing missing data in the original imagery are excluded from the loss.

\subsection{Self-Supervised Forecasting Fine-tuning}
\label{sec:finetuning}

After pre-training, we adapt the model for NDVI forecasting (Fig.~\ref{fig:training_stages}, right). The encoder weights transfer directly from pre-training. The reconstruction decoder is discarded and replaced with the observation-anchored decoder described in Section~\ref{sec:decoder}. The location encoder initializes randomly. Fine-tuning is also self-supervised: prediction targets come from the satellite archive itself, requiring no manual annotations. The model exploits decades of imagery without labeling effort.

\textbf{Variable-Target Training:} Instead of predicting a fixed horizon, we randomly sample the target timestep from the final portion of each sequence during training. For a sequence ending in 2024, one batch might predict summer 2022 while another predicts winter 2024. This exposes the model to the full range of forecast horizons during training. The decoder learns to use target conditioning to identify relevant historical context for any requested prediction.

\textbf{Input-Target Split:} Each training sample provides a sequence of historical observations and a randomly selected target. The model receives all timesteps preceding the target as input, while the target observation is excluded from the input sequence. This mirrors the operational setting where future observations do not yet exist.

\textbf{Transfer and Adaptation:} Fine-tuning uses a lower learning rate than pre-training. The encoder has learned spatial patterns from patch reconstruction and temporal dynamics from masked timestep interpolation. Large weight updates would overwrite these representations. The observation-anchored decoder and location encoder, being randomly initialized, can tolerate larger updates. This differential treatment allows new components to learn quickly while the encoder adapts gradually.

The forecasting objective combines prediction accuracy, spatial pattern correlation, and delta regularization:
\begin{equation}
    \mathcal{L}_{\text{forecast}} = \frac{1}{|\mathcal{V}|}\sum_{j \in \mathcal{V}} \ell_{\beta}(\hat{y}_j, y_j) + \lambda_1 \|\boldsymbol{\delta}\|^2 + \lambda_2 (1 - r)
\end{equation}
where $\ell_\beta$ is the Smooth $L_1$ (Huber) loss with transition threshold $\beta$, $\mathcal{V}$ is the set of valid (non-missing) pixels, $\hat{y}_j$ and $y_j$ are the predicted and ground-truth NDVI at pixel $j$, $\boldsymbol{\delta}$ is the predicted deviation from the anchor, $r$ is the per-sample Pearson correlation between predicted and ground-truth maps, and $\lambda_1$, $\lambda_2$ are loss term weights. The Smooth L1 term handles pixel-level accuracy while being less sensitive to outliers than MSE. The correlation term $(1 - r)$ directly optimizes spatial pattern quality, encouraging the model to capture the relative structure of vegetation across each tile. The delta penalty encourages the model to rely on the anchor for spatial structure and predict only genuine temporal changes.

\section{Dataset: GloSeaN}
\label{sec:dataset}

We introduce the Global Seasonal NDVI Archive (GloSeaN), a dataset of 35-year seasonal NDVI sequences across 250{,}000 globally distributed locations. Each tile consists of 264$\times$264 pixels at 30[m] Landsat resolution (covering approximately 7.9[km]$\times$7.9[km]), with 140 timesteps per location spanning 1990 to 2024 at four seasons per year. Sampling locations are derived from the SSL4EO-L dataset~\cite{stewart2023ssl4eo}, providing broad geographic coverage across diverse, human-relevant landscapes. GloSeaN is designed to satisfy the four requirements outlined in the Introduction, i.e., long-term temporal coverage, seasonally consistent sampling, fine spatial resolution, and a machine learning-ready data format.

However, no existing satellite time-series dataset meets these requirements. Vegetation forecasting benchmarks such as EarthNet2021~\cite{requena2021earthnet2021} and GreenEarthNet~\cite{benson2024contextformer} provide multi-modal inputs but span only weeks to months, and self-supervised pre-training datasets such as SSL4EO-L~\cite{stewart2023ssl4eo} sample only a handful of seasonal snapshots from disjoint two-year windows. Among dedicated long-term NDVI archives, GIMMS-derived global products and continental composites~\cite{yengoh2015gimms,li2023ndvi,li2025china} have spatial resolutions of 250[m] to 8[km]; this is too coarse to resolve sub-field, riparian, or stand-level dynamics. Pre-2000 records rely on AVHRR at similarly coarse resolution. The 30[m] Landsat-derived archives are typically delivered as global rasters rather than tile collections curated for learning. GloSeaN addresses this gap as the first 30[m], 35-year seasonal NDVI benchmark with cross-sensor harmonization across four Landsat generations, enabling decadal vegetation forecasting at field resolution.

\subsection{Sampling Locations}
\label{subsec:sampling}

The 250,000 sampling locations are derived from SSL4EO-L~\cite{stewart2023ssl4eo}, a self-supervised learning benchmark for Landsat imagery. SSL4EO-L employs a city-centered Gaussian sampling strategy: each location is drawn from a Gaussian distribution centered on one of the world's 10,000 most populous cities with a standard deviation of 50[km]. This places sampling around inhabited landscapes rather than the 70\% of Earth's surface covered by ocean and the additional ${\sim}10\%$ covered by desert, both of which would dominate a uniform random draw and contribute limited learning signal.

\begin{figure*}[!t]
    \centering
    \includegraphics[width=\textwidth]{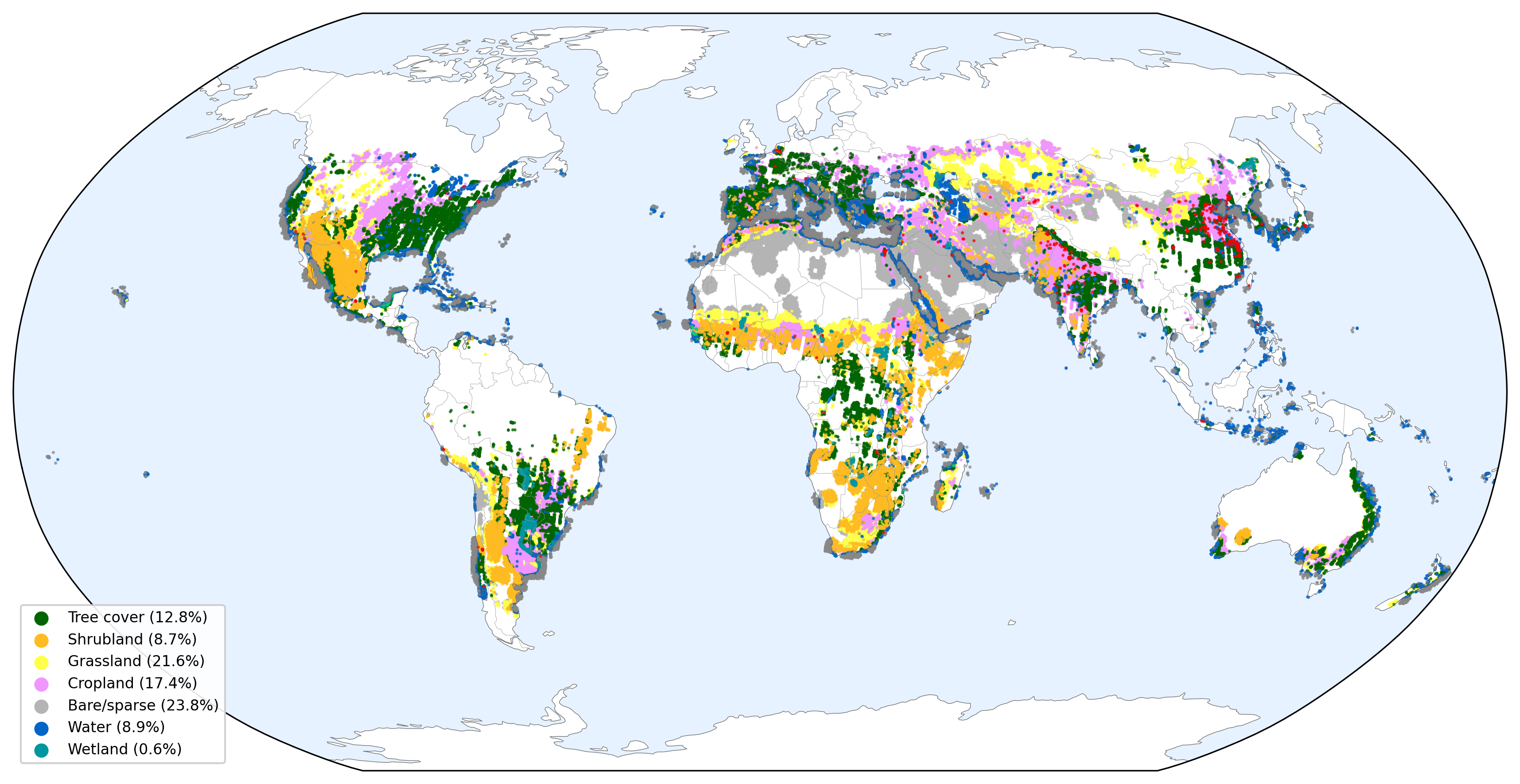}
    \caption{Global distribution of 250,000 sampling locations in GloSeaN, colored by dominant ESA WorldCover land cover class.}
    \label{fig:global_distribution}
\end{figure*}

We adopt this sampling strategy because it (i) yields high land-cover diversity per tile (a single 7.9~km scene typically spans cropland, built-up, grassland, tree cover, and water), (ii) follows the established city-centered sampling protocol used in self-supervised remote sensing benchmarks for both Sentinel-1/2~\cite{wang2023ssl4eos12} and Landsat~\cite{stewart2023ssl4eo}, and (iii) concentrates sampling on human-modified and peri-urban regions, which are the principal targets of agricultural, ecosystem-service, and land-degradation forecasting. As a consequence, GloSeaN contains no tiles above 55$^\circ$ latitude; boreal and polar biomes are outside its scope, and metrics reported here should not be extrapolated to those regimes. Figure~\ref{fig:global_distribution} shows the global distribution of sampling locations colored by dominant land cover class.

\subsection{Data Sources}
\label{subsec:sources}

GloSeaN draws from the following four Landsat missions spanning 35 years of continuous observation:

\begin{itemize}
    \item \textbf{Landsat 5 TM} (1990--2012): Primary sensor for the first two decades
    \item \textbf{Landsat 7 ETM+} (1999--2017): Overlaps with Landsat 5, subject to Scan Line Corrector (SLC) failure after May 2003
    \item \textbf{Landsat 8 OLI} (2013--present): Improved radiometric resolution (12-bit vs 8-bit)
    \item \textbf{Landsat 9 OLI-2} (2021--present): Near-identical to Landsat 8, eight-day offset orbit
\end{itemize}

All data are sourced from USGS Landsat Collection 2, Tier 1, Level 2 Surface Reflectance products accessed via Google Earth Engine.

NDVI is computed from red and near-infrared bands using the standard formula:
\begin{equation}
\text{NDVI} = \frac{\rho_{\text{NIR}} - \rho_{\text{Red}}}{\rho_{\text{NIR}} + \rho_{\text{Red}}}
\end{equation}
where $\rho$ denotes surface reflectance. Band assignments differ across sensors: TM and ETM+ use bands 3 (red) and 4 (NIR), while OLI and OLI-2 use bands 4 and 5. Collection 2 calibration reduces cross-sensor NDVI offsets to less than 0.02 NDVI units between TM/ETM+ and OLI~\cite{roy2016landsat}.

\subsection{Preprocessing Pipeline}
\label{subsec:preprocessing}

\textbf{Cloud Masking:} Cloud removal proceeds in two stages. First, scenes exceeding 70\% cloud cover (from scene-level metadata) are excluded entirely. Second, remaining pixels are filtered using the QA\_PIXEL band, which encodes cloud state through bit flags. Pixels flagged for cirrus (bit 2), cloud (bit 3), or cloud shadow (bit 4) are masked before compositing.

\textbf{Surface Reflectance Scaling:} Collection 2 Level-2 products store surface reflectance as scaled integers. We apply the standard scaling factors ($\rho = \text{DN} \times 0.0000275 - 0.2$) to convert digital numbers to physical reflectance values before NDVI computation.

\textbf{Seasonal Compositing:} Observations are aggregated into 90-day windows centered on astronomical season boundaries, as listed in Table~\ref{tab:compositing}:

\begin{table}[ht]
\centering
\caption{Seasonal compositing windows centered on astronomical season boundaries.}
\label{tab:compositing}
\begin{tabular}{llc}
\hline
Season & Center Date & Window \\
\hline
Spring & March 20 & Feb 3 -- May 3 \\
Summer & June 21 & May 7 -- Aug 4 \\
Fall & September 22 & Aug 8 -- Nov 5 \\
Winter & December 21 & Nov 6 -- Feb 3 \\
\hline
\end{tabular}
\end{table}

Within each window, the median of all cloud-free observations is computed per pixel. This approach reduces residual cloud contamination and provides flexibility for capturing cloud-free observations while maintaining seasonal consistency. Pixels with no valid observations within a window are assigned a NoData value of $-9999$.

\textbf{Spatial and Temporal Coverage:} After cloud masking and 90-day median compositing, residual NoData remains regionally concentrated and is dominated by atmospheric persistence and sensor availability rather than masking efficacy. Tropical (K\"oppen-A) summer composites average 22\% NoData per band, with the year-round tropical mean at 16--18\%; arid (B), temperate (C), continental (D), and polar (E) zones stay below 8\% in every season except for a 6--7\% winter peak in C and D. The full K\"oppen $\times$ season grid is reported in Appendix~\ref{app:dataset_characterization}. The active sensor mix also varies across the 35-year record, with mean per-band NoData declining monotonically as platforms come online; the Landsat~7 SLC failure (May~31, 2003) is the principal known artifact, and the 90-day median composite absorbs most of its stripes. Per-era statistics are tabulated in Appendix~\ref{app:dataset_characterization}.

\subsection{Dataset Statistics}
\label{subsec:statistics}

Table~\ref{tab:dataset_stats} summarizes the key characteristics of GloSeaN.

\begin{table}[ht]
\centering
\caption{GloSeaN dataset specifications}
\label{tab:dataset_stats}
\begin{tabular}{ll}
\hline
Attribute & Value \\
\hline
Locations sampled & 250,000 \\
Locations after completeness filter & 200,000 \\
Temporal span & 35 years (1990--2024) \\
Seasons per year & 4 \\
Total timesteps per location & 140 \\
Spatial dimensions & 264 $\times$ 264 pixels \\
Pixel resolution & 30[m] \\
Tile extent & $\sim$7.9[km] $\times$ 7.9[km] \\
NDVI range & $[-1, 1]$ \\
NoData value & $-9999$ \\
File format & GeoTIFF \\
\hline
\end{tabular}
\end{table}

Temporal completeness varies by region and period. High-latitude locations (above 52.5$^\circ$) experience incomplete winter coverage due to polar night. Tropical regions show elevated NoData rates from persistent cloud cover. The 2012--2013 sensor gap affects all locations, although the 90-day window often captures sufficient observations from late Landsat 5 or early Landsat 8 acquisitions.

\subsection{Land Cover Distribution}
\label{subsec:landcover}

Each tile is assigned a dominant land cover class based on ESA WorldCover v200~\cite{zanaga2022esa} at 10[m] resolution. This provides insight into the landscape diversity captured by the dataset. The dominant class is determined by computing a pixel histogram across all 11 ESA classes and selecting the most frequent. Table~\ref{tab:landcover} shows the distribution.

\begin{table}[ht]
\centering
\caption{Land cover distribution across GloSeaN tiles based on ESA WorldCover v200 dominant class assignment.}
\label{tab:landcover}
\begin{tabular}{clrr}
\hline
Code & Class & Count & \% \\
\hline
10 & Tree cover & 32,111 & 12.8 \\
20 & Shrubland & 21,665 & 8.7 \\
30 & Grassland & 54,049 & 21.6 \\
40 & Cropland & 43,436 & 17.4 \\
50 & Built-up & 415 & 0.2 \\
60 & Bare/sparse & 59,554 & 23.8 \\
70 & Snow and ice & 0 & 0.0 \\
80 & Water & 22,159 & 8.9 \\
90 & Wetland & 1,624 & 0.7 \\
95 & Mangroves & 56 & 0.0 \\
100 & Moss and lichen & 5 & 0.0 \\
\hline
\end{tabular}
\end{table}

The dataset exhibits diverse land cover representation, with no single class exceeding 24\% of tiles. The absence of snow and ice reflects the predominantly mid-latitude distribution of sampling locations, which are concentrated around the world's most populous cities.

\begin{figure*}[!t]
    \centering
    \includegraphics[width=\textwidth]{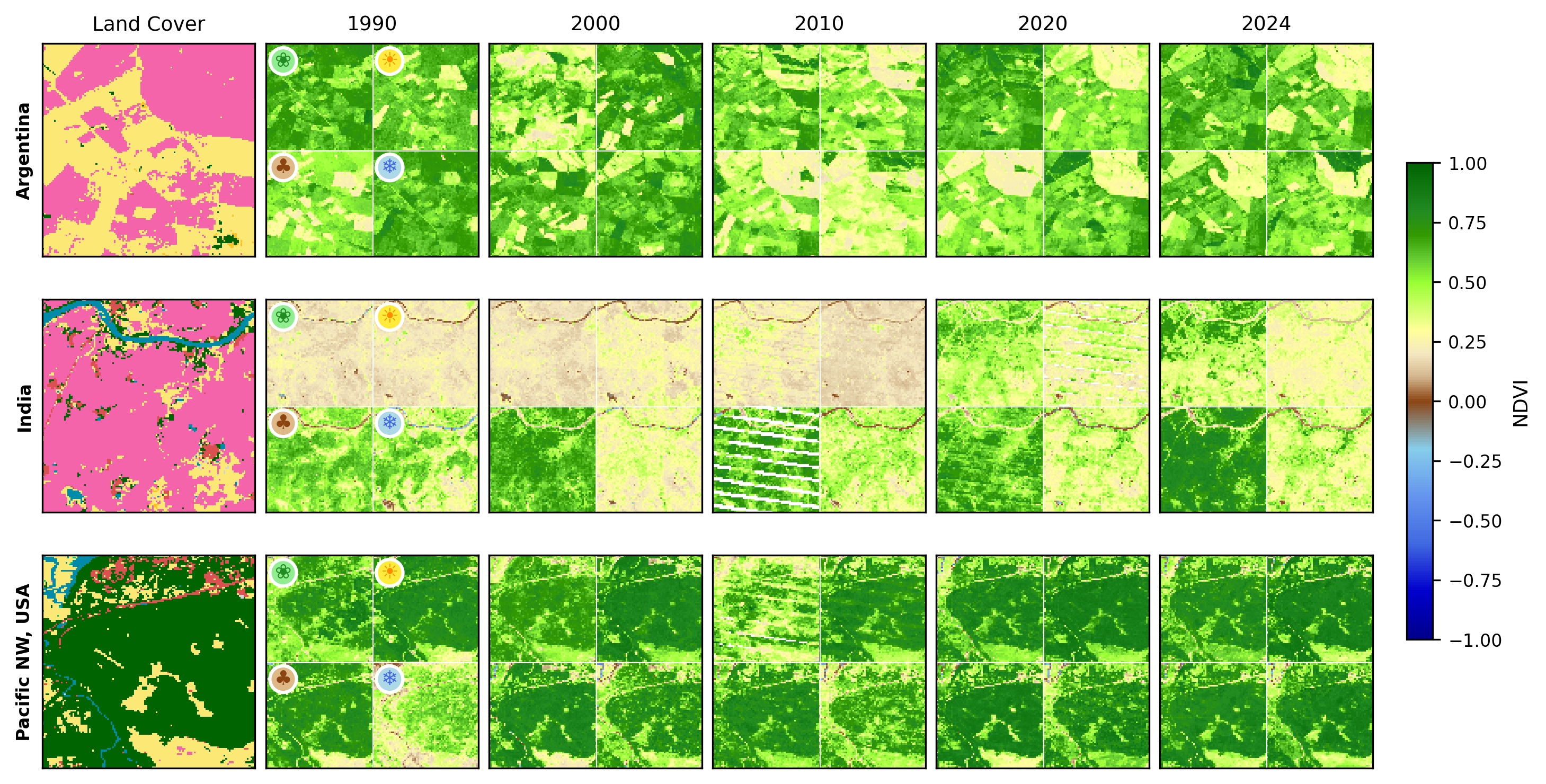}
    \caption{NDVI examples from three locations: Entre R\'{i}os, Argentina ($-31.2^\circ$, $-58.6^\circ$), Chhattisgarh, India ($21.7^\circ$, $81.8^\circ$), and Pacific NW, USA ($47.1^\circ$, $-122.7^\circ$). Each year shows four seasons as a 2$\times$2 grid: spring (top-left), summer (top-right), fall (bottom-left), winter (bottom-right).}
    \label{fig:ndvi_examples}
\end{figure*}

Figure~\ref{fig:ndvi_examples} illustrates multi-decadal NDVI sequences from three locations spanning different climate regimes.

\subsection{Train/Validation/Test Splits}
\label{subsec:splits}

\textbf{Spatial Blocking:} We partition GloSeaN into training, validation, and test sets using spatial blocking. Naive random splits allow nearby locations with correlated vegetation patterns to appear in both train and test sets, inflating performance estimates~\cite{ploton2020spatial}. Following GreenEarthNet~\cite{benson2024contextformer}, we adopt an out-of-distribution (OOD) evaluation framework that separately measures spatial and temporal generalization.

\textbf{Block Allocation:} We apply $K$-means clustering to the (latitude, longitude) coordinates of the 200{,}000 cleaned tiles, producing 100 spatial blocks. Whole blocks are then assigned to one of two location pools: \emph{Pool~A}, which consists of 177{,}523 locations and provides all training and in-distribution evaluation data, and \emph{Pool~B}, which consists of 22{,}477 locations and is held out for spatial OOD evaluation. Block-level allocation guarantees complete geographic separation: no Pool~A location shares a $K$-means block with any Pool~B location.

\begin{figure}[!t]
    \centering
    \includegraphics[width=0.9\columnwidth]{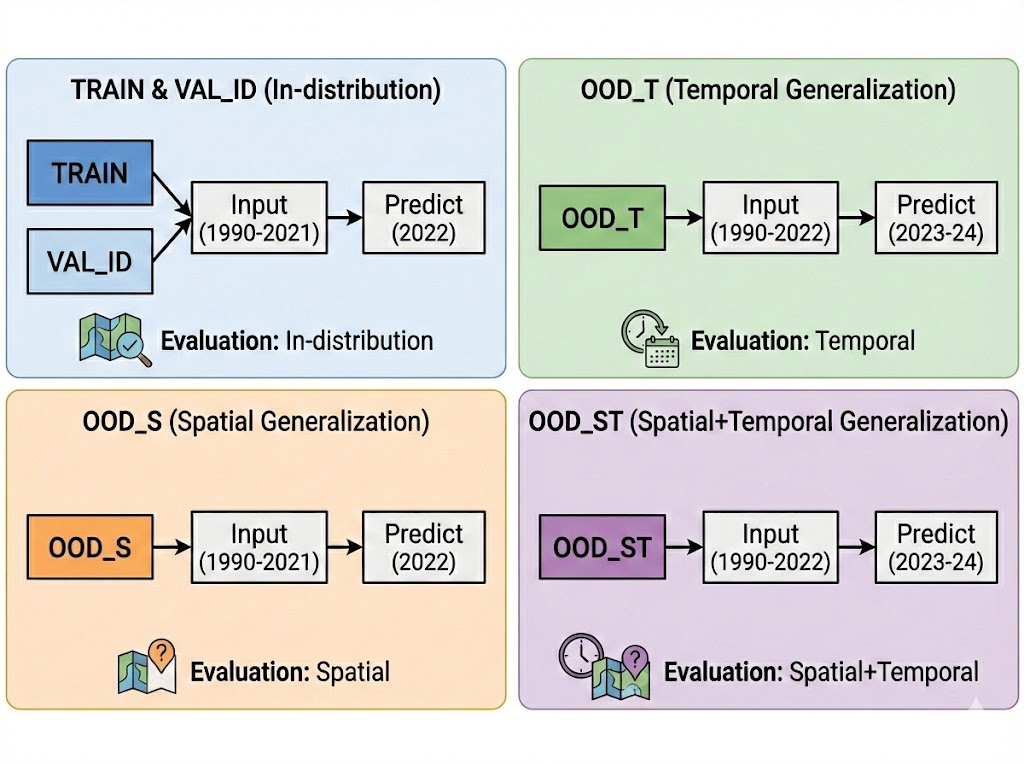}
    \caption{Out-of-distribution evaluation framework. Each split tests a different generalization challenge: in-distribution (same locations and time), temporal (future prediction), spatial (unseen locations), and spatial-temporal (both).}
    \label{fig:evaluation}
\end{figure}

\textbf{Temporal Splits:} Within each pool we further partition by prediction horizon. Pool~A is split into three temporal subsets (\texttt{train}, \texttt{val\_id}, \texttt{OOD-t}); Pool~B is split into two (\texttt{OOD-s}, \texttt{OOD-st}). The five resulting splits are summarized in Table~\ref{tab:splits}: \texttt{train} and \texttt{val\_id} share the same horizon and differ only in held-out locations within Pool~A, \texttt{OOD-t} measures temporal generalization at held-out Pool~A locations evaluated on 2023--24, \texttt{OOD-s} measures spatial generalization at the training-seen horizon, and \texttt{OOD-st} compounds both shifts. Figure~\ref{fig:evaluation} illustrates the evaluation framework.

\begin{table}[ht]
\centering
\caption{Dataset splits for spatial and temporal generalization evaluation. Pool~A locations supply train, val\_id, and OOD-t; Pool~B locations supply OOD-s and OOD-st.}
\label{tab:splits}
\resizebox{\columnwidth}{!}{%
\begin{tabular}{llrccc}
\hline
Pool & Split & Samples & Input & Predict & Evaluation \\
\hline
A & train   & 157,523 & 1990--2021 & 2022     & --- \\
A & val\_id &   8,000 & 1990--2021 & 2022     & In-distribution \\
A & OOD-t   &  12,000 & 1990--2022 & 2023--24 & Temporal \\
B & OOD-s   &  22,477 & 1990--2021 & 2022     & Spatial \\
B & OOD-st  &  22,477 & 1990--2022 & 2023--24 & Spatial $+$ Temporal \\
\hline
\end{tabular}%
}
\end{table}

\textbf{Split Balance:} Pool~A (training, validation, and temporal evaluation) and Pool~B (spatial and spatio-temporal evaluation) are formed by random K-means block allocation rather than stratified sampling. Pool~B is therefore not guaranteed to mirror Pool~A's climate or land-cover composition. We audit balance along K\"oppen-Geiger climate~\cite{beck2018koppen} and ESA WorldCover land cover. The two classes of greatest forecasting interest are well balanced: Cropland accounts for 20.3\% of Pool~A and 20.8\% of Pool~B, and Tree cover for 14.6\% and 13.6\% respectively. Two correlated over-representations emerge in Pool~B and reflect a single allocation draw: Arid (K\"oppen~B) rises from 48.6\% (Pool~A) to 61.8\% (Pool~B), and Shrubland from 7.6\% to 18.6\%, since Shrubland is the dominant cover within arid zones. We retain this design because block-level spatial separation is the only configuration that prevents phenological leakage between training and OOD-s evaluation. Per-class counts and percentages are tabulated in Appendix~\ref{app:dataset_characterization}.

\section{Experiments}
\label{sec:experiments}

\subsection{Experimental Setup}
\label{subsec:setup}

\textbf{Evaluation Metrics:}
We evaluate the forecasting performance using the following four complementary metrics: mean absolute error (MAE), root mean squared error (RMSE), $r^2$, and bias. MAE measures the average prediction error in NDVI units, providing direct physical interpretability. RMSE penalizes large deviations more strongly. The squared Pearson correlation ($r^2$) quantifies how well predictions track observations, measuring spatial-pattern fidelity regardless of bias or scale. It differs from the coefficient of determination ($R^2$), which under our aggregation is either dominated by inter-location NDVI magnitude or destabilized at homogeneous tiles (e.g., water and bare soil). Finally, absolute bias quantifies the difference between the mean prediction and mean observation, detecting systematic overestimation or underestimation.

\begin{equation}
\text{MAE} = \frac{1}{n}\sum_{i=1}^{n} |y_i - \hat{y}_i|
\end{equation}
\begin{equation}
\text{RMSE} = \sqrt{\frac{1}{n}\sum_{i=1}^{n} (y_i - \hat{y}_i)^2}
\end{equation}
\begin{equation}
r^2 = \left( \frac{\sum_i (y_i - \bar{y})(\hat{y}_i - \bar{\hat{y}})}{\sqrt{\sum_i (y_i - \bar{y})^2} \sqrt{\sum_i (\hat{y}_i - \bar{\hat{y}})^2}} \right)^2
\end{equation}
\begin{equation}
\text{Bias} = \left| \frac{1}{n}\sum_{i=1}^{n} \hat{y}_i - \frac{1}{n}\sum_{i=1}^{n} y_i \right|
\end{equation}
where $y_i$ is the observed value, $\hat{y}_i$ is the predicted value, and $\bar{y}$ is the mean of all observations. All metrics are computed independently for each sample (center-cropped to 256$\times$256 pixels) and then averaged across the evaluation set. This per-sample aggregation ensures that $r^2$ and bias measure how well baselines predict year-to-year vegetation changes within each location, rather than being dominated by the large NDVI differences between locations (e.g., forests versus deserts).

\textbf{Implementation:}
SeasonalViT is implemented in PyTorch and trained on 2$\times$ NVIDIA L40S GPUs (46~GB VRAM each). Input images are center-cropped from 264$\times$264 to 256$\times$256 pixels because Swin-T requires dimensions divisible by 32. Architectural details and training hyperparameters are listed in Tables~\ref{tab:common} and~\ref{tab:hyperparams} (Appendix~\ref{app:details}).

\textbf{Computational Complexity:}
SeasonalViT has 80.65~M parameters and requires 1,419.7~GFLOPs per forward pass. Pretraining ran for 79.6 wall-clock hours and forecasting fine-tuning for 31.7 hours on the same 2$\times$ L40S configuration. A per-component breakdown is given in Table~\ref{tab:params} and the full training configuration in Appendix~\ref{app:details}.

\textbf{Masked Pre-training:}
We pre-train on the GloSeaN training set using the masked reconstruction procedure described in Section~\ref{sec:pretraining}, for 40 epochs using AdamW and per-GPU batch size 32. Each training sample is subsampled to 12 random years per forward pass, which reduces memory and allows a larger batch size and faster training. The resulting encoder is task-agnostic and can be reused for downstream tasks beyond NDVI forecasting, e.g., classification, change detection, or disturbance attribution. Remaining hyperparameters are listed in Table~\ref{tab:hyperparams}.

\textbf{Forecasting Training:}
We attach the observation-anchored decoder to the pretrained encoder and fine-tune for 20 epochs with per-GPU batch size 14 to predict the four 2022 seasons. We freeze the spatial encoder both to preserve its pretrained features and to remove the largest backward pass, which permits a larger fine-tuning batch. The randomly-initialized decoder and location encoder train at a higher learning rate than the pretrained components. The fine-tuning loss combines a Smooth $L_1$ reconstruction term, a per-sample correlation term, and a delta-supervision term. Loss weights and optimizer settings are listed in Table~\ref{tab:hyperparams}.

\textbf{Evaluation Protocol:}
We evaluate on four splits defined in Table~\ref{tab:splits}. The val\_id split measures in-distribution performance on held-out samples from the same locations and time period as training. The OOD-t split tests temporal generalization by predicting 2023--2024 seasons. The OOD-s split tests spatial generalization on geographically disjoint locations. The OOD-st split combines both challenges, representing realistic deployment conditions where models must generalize to new locations and future time periods simultaneously. We focus our analysis on OOD splits, as in-distribution performance provides limited insight into real-world applicability.

\subsection{Results}
\label{subsec:results}

\textbf{Compared Methods:}
We compare SeasonalViT against eight baselines spanning three categories.

\emph{Non-ML methods -} Persistence returns the most recent observation (the preceding season). Previous Year copies the same season from one year prior. Climatology predicts the per-pixel mean NDVI for that season across all available years. All three operate per-pixel with no learned parameters.

\emph{ML methods -} Linear Trend fits a per-pixel ordinary least squares (OLS) regression over historical same-season values and extrapolates to the target year. Kalman Filter applies a local linear trend state-space model (level and slope) updated per same-season observation. LightGBM~\cite{ke2017lightgbm} trains gradient-boosted trees on per-pixel temporal features: the last five same-season values, same-season mean and standard deviation, trend slope, and season identifier (500 boosting rounds, 31 leaves).

\emph{Deep learning methods -} ConvLSTM~\cite{shi2015convlstm} uses a two-layer convolutional LSTM encoder (hidden dimensions [32, 64]) followed by a convolutional decoder. PredRNN~\cite{wang2017predrnn} uses a three-layer spatiotemporal LSTM (hidden dimensions [64, 64, 64]) with zigzag memory flow between layers. Both process the full 140-timestep sequence and are trained with $L_1$ loss for 20 epochs. Foundation models (SatMAE, Prithvi-EO-2.0, TiMo) are excluded as they accept at most ten timesteps, and cannot process 140-step sequences without major architectural modification.

\begin{table*}[!htbp]
\centering
\caption{Overall results on OOD-s (predict 2022).}
\label{tab:results}
\renewcommand{\arraystretch}{1.15}
\setlength{\tabcolsep}{12pt}
\begin{tabular}{cl cccc}
\toprule
& Method & MAE $\downarrow$ & RMSE $\downarrow$ & $r^{2}$ $\uparrow$ & Bias $\downarrow$ \\
\midrule
\multirow{3}{*}{\rotatebox[origin=c]{90}{\scriptsize\textsc{Non-ML}}}
& Persistence & 0.1173 & 0.2088 & 0.261 & 0.054 \\
& Previous year & 0.0903 & 0.1643 & 0.559 & 0.030 \\
& Climatology & 0.0888 & 0.1732 & 0.589 & 0.052 \\
\midrule
\multirow{3}{*}{\rotatebox[origin=c]{90}{\scriptsize\textsc{ML}}}
& Linear trend & 0.0826 & 0.1561 & 0.604 & 0.033 \\
& Kalman filter & 0.0863 & 0.1648 & 0.599 & 0.029 \\
& LightGBM & 0.0821 & 0.1543 & 0.606 & 0.032 \\
\midrule
\multirow{3}{*}{\rotatebox[origin=c]{90}{\scriptsize\textsc{Deep}}}
& ConvLSTM & 0.0818 & 0.1554 & 0.608 & 0.036 \\
& PredRNN & 0.0809 & 0.1545 & 0.611 & 0.032 \\
& SeasonalViT (ours)& \textbf{0.0668} & \textbf{0.1275} & \textbf{0.624} & \textbf{0.030} \\
\bottomrule
\end{tabular}
\end{table*}

\textbf{Spatial Generalization:}
Table~\ref{tab:results} reports results on OOD-s, where models predict 2022 NDVI at geographically unseen locations. SeasonalViT achieves the best performance on all three metrics (MAE 0.0668, $r^2$ 0.624, Bias 0.030). Results separate into three tiers: non-ML baselines form the weakest group, ML methods (Linear Trend, Kalman Filter, LightGBM) cluster together at intermediate performance, and deep learning methods form the strongest tier, with SeasonalViT at the top. Linear Trend already outperforms Climatology, indicating that extrapolating temporal trends matters beyond averaging seasonal values. The gap between Previous Year and Climatology is small, suggesting that same-season correlation provides a strong baseline even without multi-year aggregation.

\begin{table*}[!htbp]
\centering
\caption{Temporal generalization on OOD-t and OOD-st.}
\label{tab:temporal}
\renewcommand{\arraystretch}{1.15}
\setlength{\tabcolsep}{5pt}
\footnotesize
\begin{tabular}{cl cccccccc}
\toprule
& & \multicolumn{2}{c}{OOD-t 2023} & \multicolumn{2}{c}{OOD-t 2024} & \multicolumn{2}{c}{OOD-st 2023} & \multicolumn{2}{c}{OOD-st 2024} \\
\cmidrule(lr){3-4} \cmidrule(lr){5-6} \cmidrule(lr){7-8} \cmidrule(lr){9-10}
& Method & MAE $\downarrow$ & $r^{2}$ $\uparrow$ & MAE $\downarrow$ & $r^{2}$ $\uparrow$ & MAE $\downarrow$ & $r^{2}$ $\uparrow$ & MAE $\downarrow$ & $r^{2}$ $\uparrow$ \\
\midrule
\multirow{3}{*}{\rotatebox[origin=c]{90}{\scriptsize\textsc{Non-ML}}}
& Persistence & 0.1491 & 0.257 & 0.1679 & 0.224 & 0.1147 & 0.301 & 0.1320 & 0.241 \\
& Previous year & 0.0958 & 0.515 & 0.1113 & 0.512 & 0.0854 & 0.527 & 0.0962 & 0.569 \\
& Climatology & 0.1026 & 0.514 & 0.1250 & 0.517 & 0.0913 & 0.548 & 0.1115 & 0.576 \\
\midrule
\multirow{3}{*}{\rotatebox[origin=c]{90}{\scriptsize\textsc{ML}}}
& Linear trend & 0.0903 & 0.536 & 0.1059 & 0.548 & 0.0827 & 0.575 & 0.0940 & 0.603 \\
& Kalman filter & 0.0906 & 0.538 & 0.1041 & 0.549 & 0.0835 & 0.556 & 0.0897 & 0.593 \\
& LightGBM & 0.0895 & 0.538 & 0.1058 & 0.549 & 0.0813 & 0.577 & 0.0935 & 0.605 \\
\midrule
\multirow{3}{*}{\rotatebox[origin=c]{90}{\scriptsize\textsc{Deep}}}
& ConvLSTM & 0.0884 & 0.541 & 0.1053 & 0.551 & 0.0803 & 0.580 & 0.0929 & 0.608 \\
& PredRNN & 0.0880 & 0.545 & 0.1045 & 0.552 & 0.0795 & 0.582 & 0.0921 & 0.613 \\
& SeasonalViT (ours) & \textbf{0.0854} & \textbf{0.557} & \textbf{0.1042} & \textbf{0.558} & \textbf{0.0774} & \textbf{0.592} & \textbf{0.0918} & \textbf{0.622} \\
\bottomrule
\end{tabular}
\end{table*}

\textbf{Temporal Generalization:}
Table~\ref{tab:temporal} evaluates generalization to future years (2023--2024) on both seen and unseen locations. SeasonalViT leads on all four splits. As expected, all methods degrade from 2023 to 2024, since training ends in 2022 and prediction distance increases. The OOD-st setting combines spatial and temporal distribution shift, forming the hardest evaluation; SeasonalViT still achieves the best MAE and $r^2$ in both years. The $r^2$ margin over the next-best method ranges from 0.6 to 1.2 points across the four splits, suggesting the dual-scale design provides a stable advantage rather than excelling only under specific conditions.

\begin{table*}[!htbp]
\centering
\caption{Per-season results on OOD-t (predict 2023).}
\label{tab:per_season}
\renewcommand{\arraystretch}{1.15}
\setlength{\tabcolsep}{8pt}
\begin{tabular}{l cccccccc}
\toprule
& \multicolumn{2}{c}{Spring} & \multicolumn{2}{c}{Summer} & \multicolumn{2}{c}{Fall} & \multicolumn{2}{c}{Winter} \\
\cmidrule(lr){2-3} \cmidrule(lr){4-5} \cmidrule(lr){6-7} \cmidrule(lr){8-9}
Method & MAE $\downarrow$ & $r^{2}$ $\uparrow$ & MAE $\downarrow$ & $r^{2}$ $\uparrow$ & MAE $\downarrow$ & $r^{2}$ $\uparrow$ & MAE $\downarrow$ & $r^{2}$ $\uparrow$ \\
\midrule
Climatology & 0.094 & 0.436 & 0.091 & 0.482 & 0.088 & 0.482 & 0.138 & 0.415 \\
Kalman filter & 0.082 & 0.463 & 0.078 & 0.506 & 0.079 & 0.495 & 0.125 & 0.431 \\
\addlinespace
ConvLSTM & 0.084 & 0.467 & 0.079 & 0.514 & 0.078 & 0.508 & 0.126 & 0.438 \\
\addlinespace
SeasonalViT (ours) & \textbf{0.078} & \textbf{0.507} & \textbf{0.074} & \textbf{0.551} & \textbf{0.073} & \textbf{0.546} & \textbf{0.119} & \textbf{0.484} \\
\bottomrule
\end{tabular}
\end{table*}

\begin{table*}[!htbp]
\centering
\caption{Per-land-cover results on OOD-t (predict 2023).}
\label{tab:per_landcover}
\renewcommand{\arraystretch}{1.15}
\footnotesize
\begin{tabular*}{\textwidth}{l @{\extracolsep{\fill}} cccccccccccccc}
\toprule
& \multicolumn{2}{c}{Bare/sparse} & \multicolumn{2}{c}{Shrubland} & \multicolumn{2}{c}{Grassland} & \multicolumn{2}{c}{Tree cover} & \multicolumn{2}{c}{Cropland} & \multicolumn{2}{c}{Wetland} & \multicolumn{2}{c}{Water} \\
\cmidrule(lr){2-3} \cmidrule(lr){4-5} \cmidrule(lr){6-7} \cmidrule(lr){8-9} \cmidrule(lr){10-11} \cmidrule(lr){12-13} \cmidrule(lr){14-15}
Method & MAE $\downarrow$ & $r^{2}$ $\uparrow$ & MAE $\downarrow$ & $r^{2}$ $\uparrow$ & MAE $\downarrow$ & $r^{2}$ $\uparrow$ & MAE $\downarrow$ & $r^{2}$ $\uparrow$ & MAE $\downarrow$ & $r^{2}$ $\uparrow$ & MAE $\downarrow$ & $r^{2}$ $\uparrow$ & MAE $\downarrow$ & $r^{2}$ $\uparrow$ \\
\midrule
Climatology & 0.027 & 0.552 & 0.061 & 0.729 & 0.077 & 0.650 & 0.096 & 0.619 & 0.110 & 0.543 & 0.127 & 0.594 & 0.386 & 0.120 \\
Kalman filter & 0.019 & 0.578 & 0.052 & 0.740 & 0.063 & 0.660 & 0.071 & 0.637 & 0.094 & 0.556 & 0.109 & 0.603 & 0.367 & 0.124 \\
ConvLSTM & 0.018 & 0.590 & 0.053 & 0.745 & 0.062 & 0.664 & 0.072 & 0.645 & 0.094 & 0.563 & 0.110 & 0.608 & 0.368 & 0.126 \\
SeasonalViT (ours)  & \textbf{0.014} & \textbf{0.645} & \textbf{0.047} & \textbf{0.767} & \textbf{0.055} & \textbf{0.685} & \textbf{0.058} & \textbf{0.682} & \textbf{0.086} & \textbf{0.591} & \textbf{0.100} & \textbf{0.627} & \textbf{0.356} & \textbf{0.135} \\
\bottomrule
\end{tabular*}
\end{table*}

\textbf{Seasonal Analysis:}
Table~\ref{tab:per_season} breaks down performance by season on OOD-t 2023. Winter is the hardest season across all methods, with the highest MAE and lowest $r^2$. SeasonalViT is superior, particularly in winter ($r^2$ 0.484 vs.\ 0.438 for ConvLSTM), suggesting that the dual-scale design captures year-to-year winter variability that single-pathway models fail to capture.

\textbf{Land-Cover Analysis:}
Table~\ref{tab:per_landcover} reports per-land-cover results on OOD-t 2023. SeasonalViT outperforms Climatology on every land cover class in both MAE and $r^2$. The gains vary across classes. Bare/sparse vegetation is the easiest category (MAE 0.014), likely because low and stable NDVI leaves little inter-annual variation to predict. Shrubland achieves the highest $r^2$ (0.767), possibly due to regular seasonal cycles that the dual-scale pathways can exploit. The largest absolute MAE reductions appear in tree cover (0.096$\to$0.058) and cropland (0.110$\to$0.086). These classes may benefit most because they exhibit strong but structured inter-annual variability: tree cover from growth and recovery, and cropland from rotation and management. Wetlands show an improvement (0.127$\to$0.100), consistent with the cross-year pathway capturing multi-year hydrological cycles. Water bodies remain the hardest class for all methods (MAE $\sim$0.356, $r^2$ 0.135), as NDVI carries little meaningful signal over non-vegetated surfaces.

\textbf{Forecast Horizon Analysis:}
Table~\ref{tab:horizon} reports performance at every future season available on OOD-st, from one season ahead (2023 spring, $h{=}1$) to two years ahead (2024 winter, $h{=}8$). All horizons share a single fine-tuned checkpoint and a fixed input window of 1990 spring through 2022 winter; only the target timestep changes. The $r^{2}$ remains within the range 0.52--0.58 across all eight horizons, indicating that spatial pattern fidelity is preserved at two-year leads. MAE grows modestly with horizon (0.064 at $h{=}1$ to 0.091 at $h{=}8$, a 43\% increase over two years). RMSE grows much faster, more than doubling from 0.100 to 0.209 (a 110\% increase). This widening gap between MAE and RMSE means that typical-case accuracy degrades slowly with lead time, but the tail of high-error locations grows substantially: by $h{=}8$ the RMSE is 2.3 times the MAE, compared with 1.6 times at $h{=}1$. This pattern is consistent with the general forecasting principle that the recent past best explains the near future: as horizon grows, the probability rises that unmodeled events between the context window and the target (drought, fire, land-use change, and climate anomalies) alter vegetation in ways historical context cannot anticipate, and locations where this assumption breaks dominate the high-error tail. Within each year, fall and winter remain harder than spring and summer, consistent with the seasonal breakdown in Table~\ref{tab:per_season}. \rev{The bias stays close to 0.05 across all horizons, approximately invariant to lead time.}

\begin{table}[!htbp]
\centering
\caption{Forecast horizon analysis on OOD-st. A single SeasonalViT checkpoint is evaluated at all horizons; the input window is fixed at 1990 spring through 2022 winter (idx 0 to 131), and only the target timestep varies. Lead time $h$ is measured in seasons after the last input observation.}
\label{tab:horizon}
\renewcommand{\arraystretch}{1.15}
\setlength{\tabcolsep}{8pt}
\begin{tabular}{c l cccc}
\toprule
$h$ & Target & MAE $\downarrow$ & RMSE $\downarrow$ & $r^{2}$ $\uparrow$ & \rev{Bias $\downarrow$} \\
\midrule
1 & 2023 spring & 0.064 & 0.100 & 0.578 & \rev{0.043} \\
2 & 2023 summer & 0.076 & 0.132 & 0.542 & \rev{0.047} \\
3 & 2023 fall   & 0.085 & 0.122 & 0.556 & \rev{0.057} \\
4 & 2023 winter & 0.085 & 0.152 & 0.569 & \rev{0.053} \\
5 & 2024 spring & 0.076 & 0.141 & 0.554 & \rev{0.049} \\
6 & 2024 summer & 0.086 & 0.213 & 0.522 & \rev{0.051} \\
7 & 2024 fall   & 0.093 & 0.189 & 0.533 & \rev{0.051} \\
8 & 2024 winter & 0.091 & 0.209 & 0.565 & \rev{0.051} \\
\bottomrule
\end{tabular}
\end{table}

\begin{figure*}[!t]
  \centering
  \includegraphics[width=\textwidth]{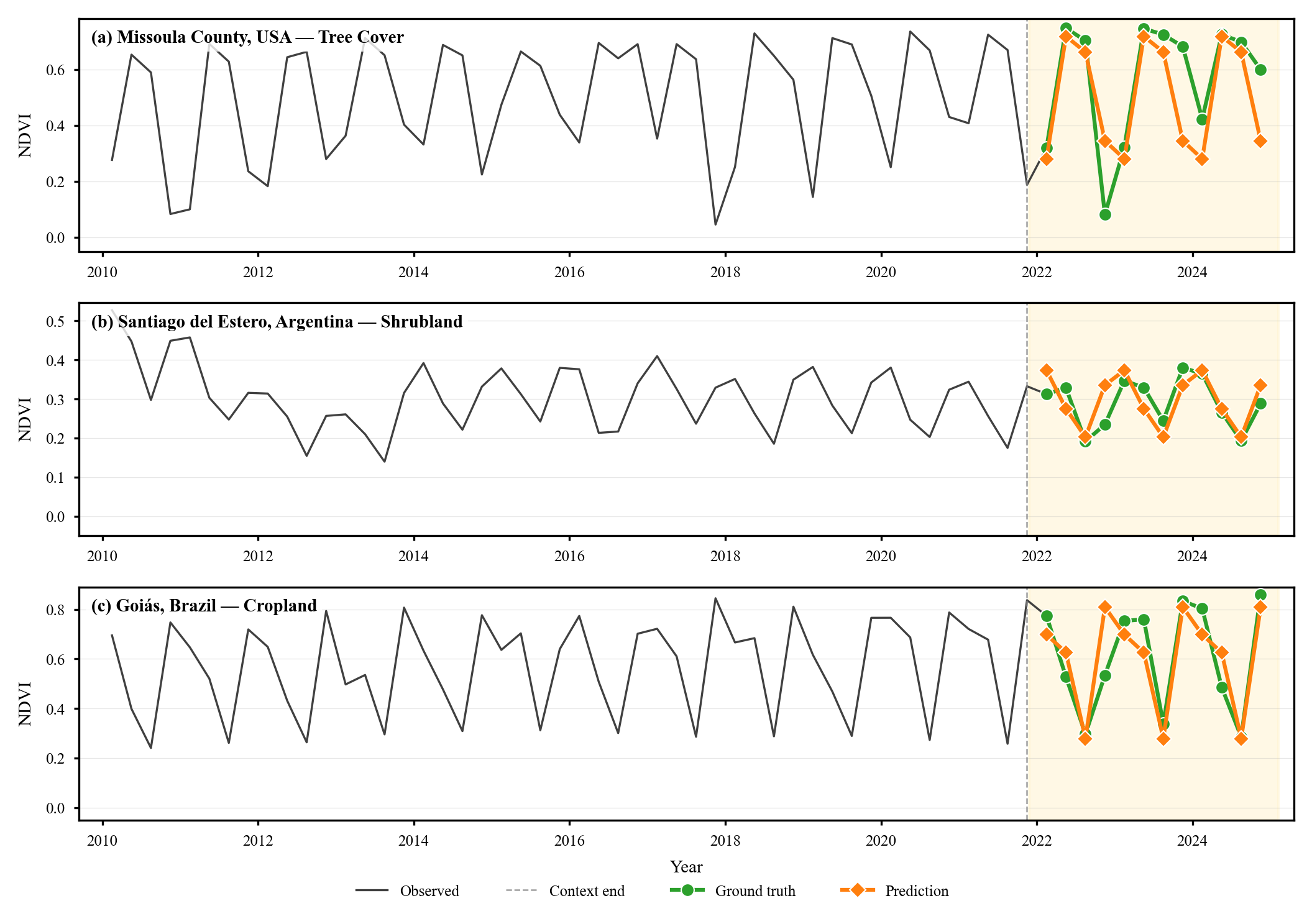}
  \caption{Tile-averaged NDVI trajectories (2010--2024) for the same three samples as Fig.~\ref{fig:spatial_comparison}. Black line: observed seasonal NDVI; green line with markers: ground truth for 2022--2024; orange line with markers: SeasonalViT prediction. The dashed vertical line marks the context boundary.}
  \label{fig:temporal_trajectories}
\end{figure*}

\begin{figure*}[!t]
  \centering
  \includegraphics[width=\textwidth]{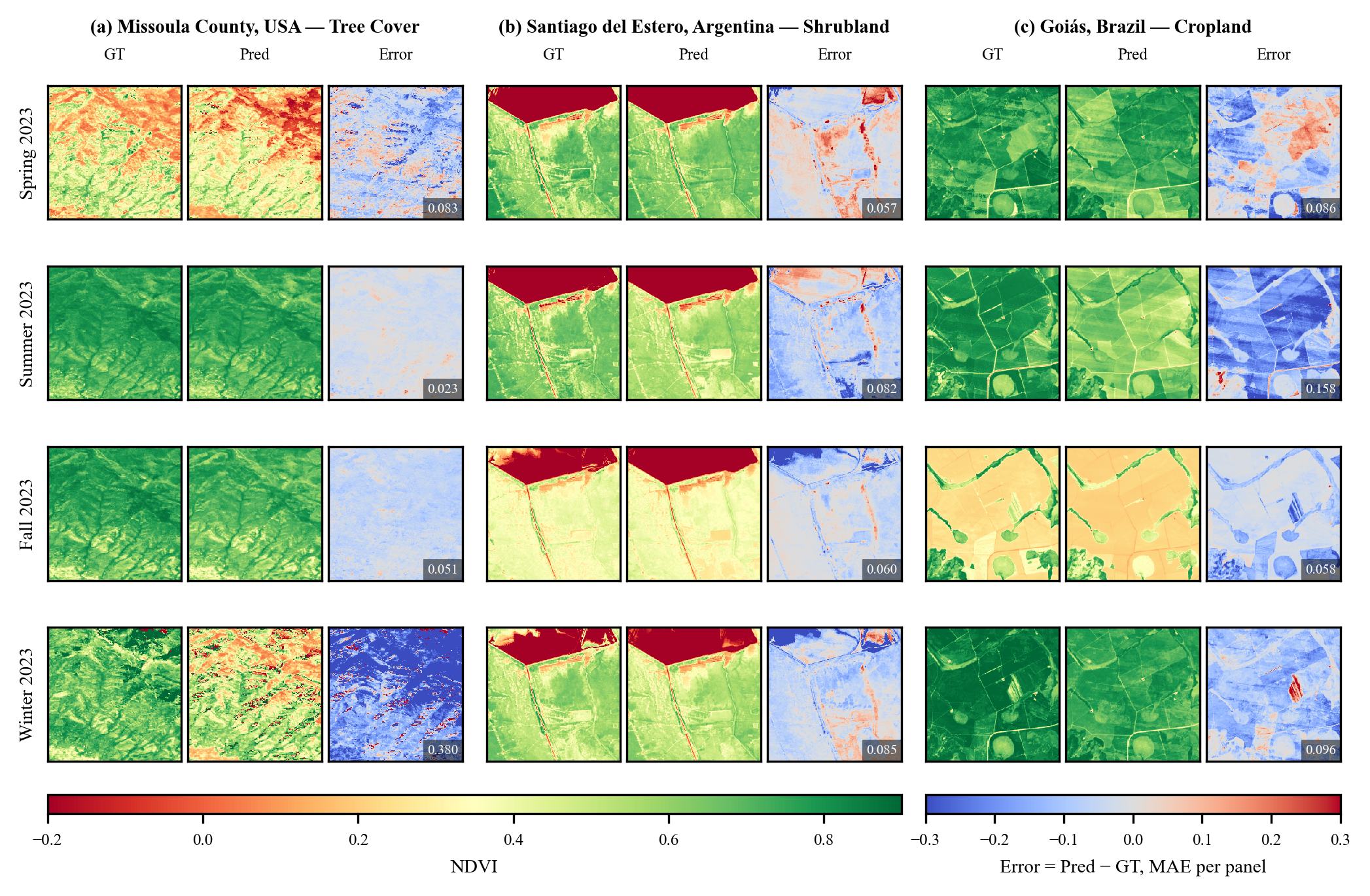}
  \caption{Qualitative prediction results for three geographically diverse samples: (a) temperate forest in Missoula County, USA ($47.1^\circ$, $-114.2^\circ$); (b) semi-arid shrubland in Santiago del Estero, Argentina ($-27.1^\circ$, $-63.6^\circ$); (c) irrigated cropland in Goi\'{a}s, Brazil ($-17.8^\circ$, $-52.2^\circ$). Each group shows ground truth NDVI, SeasonalViT prediction, and signed error for the four seasons of 2023. Per-panel MAE values are overlaid on the error maps.}
  \label{fig:spatial_comparison}
\end{figure*}

\textbf{Visual Assessment:}
Figures~\ref{fig:temporal_trajectories} and~\ref{fig:spatial_comparison} present qualitative results for three samples spanning tree cover, shrubland, and cropland. Figure~\ref{fig:temporal_trajectories} plots tile-averaged NDVI from 2010 to 2024, with predictions covering up to three years (12 seasons) beyond the context boundary. The model captures seasonal amplitude across all three land cover types. Cropland exhibits the largest NDVI swings (roughly from 0.2 to 0.85), and the model tracks these variations despite their irregularity. The shrubland predictions show the tightest fit, consistent with its high $r^2$ in Table~\ref{tab:per_landcover}.

Figure~\ref{fig:spatial_comparison} compares spatial predictions against ground truth for the four seasons of 2023. Field boundaries and within-tile vegetation gradients are preserved in the predictions. Tree cover achieves the lowest per-panel MAE values. Winter produces the highest errors across all three samples, matching the seasonal breakdown in Table~\ref{tab:per_season}. The shrubland error maps show spatially coherent patches rather than uniform noise, indicating the model slightly underestimates peak greenness in high-NDVI seasons. Cropland errors concentrate at field edges, where sharp NDVI transitions at the 30[m] pixel scale are difficult to resolve.

\begin{table*}[!htbp]
\centering
\caption{Ablation study on OOD-s (predict 2022). Each row removes one component from SeasonalViT. All variants, including SeasonalViT, are trained for 10 epochs.}
\label{tab:ablation}
\renewcommand{\arraystretch}{1.15}
\setlength{\tabcolsep}{12pt}
\begin{tabular}{l cccc}
\toprule
Variant & MAE $\downarrow$ & RMSE $\downarrow$ & $r^{2}$ $\uparrow$ & Bias $\downarrow$ \\
\midrule
SeasonalViT (ours) & \textbf{0.0670} & \textbf{0.1275} & 0.588 & 0.0384 \\
\midrule
No anchor         & 0.0728 & 0.1363 & 0.266 & \textbf{0.0372} \\
Last-step anchor  & 0.0789 & 0.1422 & 0.531 & 0.0415 \\
Cross-season only & 0.0679 & 0.1284 & 0.584 & 0.0395 \\
Cross-year only   & 0.0676 & 0.1281 & \textbf{0.590} & 0.0385 \\
No pre-training   & 0.0696 & 0.1300 & 0.577 & 0.0418 \\
\bottomrule
\end{tabular}
\end{table*}

\textbf{Ablation Studies:}
We isolate each design choice by removing one component at a time from SeasonalViT and re-evaluating on OOD-s 2022. All variants, including SeasonalViT, are trained for ten epochs to keep compute comparable across runs. Five variants are tested: (i) no anchor replaces the observation-anchored decoder with direct NDVI regression; (ii) last-step anchor replaces the same-season anchor with the most recent observation in the input sequence (e.g., for a summer 2022 prediction, the anchor becomes spring 2022 instead of summer 2021); (iii) cross-season only removes the cross-year pathway; (iv) cross-year only removes the cross-season pathway; (v) no pre-training initializes the Swin encoder from ImageNet weights and skips the NDVI masked-reconstruction stage.

Table~\ref{tab:ablation} reports the ablation results. The same-season anchor has the largest impact on performance. Replacing it with a last-step anchor increases the MAE by 17.7\%, representing the largest degradation among all ablated configurations. Removing the anchor altogether reduces the $r^2$ score from 0.588 to 0.266, as the decoder must predict absolute NDVI values rather than deviations from a seasonally aligned reference. Consequently, it loses the implicit seasonal prior provided by the same-season anchor. Pre-training yields a smaller but consistent improvement: removing it increases the MAE by 3.8\% and raises the bias to 0.042. The contribution of the dual-scale temporal architecture is more modest under the present computational budget. Removing either temporal pathway leads to a slight increase in MAE, indicating that both provide complementary information, although the difference remains within 1.3\%. This suggests that further exploration of the balance between the two pathways may yield a more computationally efficient architecture without substantially compromising predictive performance.

\textbf{Performance Across Latitude, Climate, and Cloud Regimes:}
We stratify OOD-s 2022 performance along three axes: latitude band, climatic region (K\"oppen-Geiger major class~\cite{beck2018koppen}), and cloud-contamination regime. Performance is consistent across latitude (MAE 0.028--0.095) and across climatic regions (MAE 0.037--0.062 across K\"oppen A/B/C). The cloud-contamination axis is the most informative. From the cleanest to the cloudiest bin, ranked by input-window NoData fraction, MAE rises 29\% (0.059 to 0.076) and RMSE rises 2.2$\times$ (0.082 to 0.182), while \rev{bias stays in the range 0.037--0.045 across all three bins. Cloud contamination therefore inflates the tail of the error distribution rather than the systematic offset.} Full per-stratum tables appear in Appendix~\ref{app:stratified_performance}.

\textbf{Geographic Distribution of Forecast Residuals:}
\label{subsec:geo_strata}

\begin{figure*}[!p]
  \centering
  \includegraphics[width=\textwidth,height=0.85\textheight,keepaspectratio]{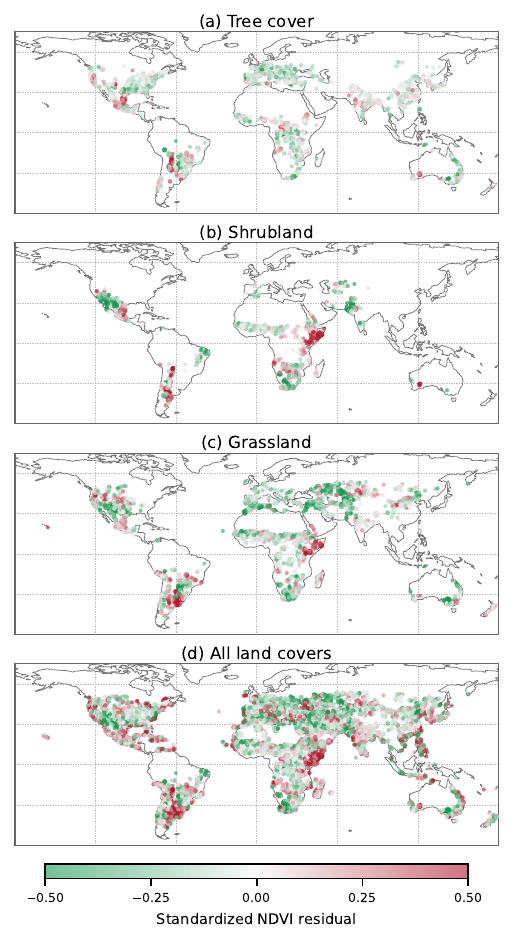}
  \caption{Per-tile standardized forecast residual $z_t$ on 2022 evaluation forecasts: the gap between predicted and observed 2022-mean NDVI for tile~$t$, divided by the tile's historical NDVI variability (1990--2021). Panels (a)--(c): tiles whose ESA WorldCover dominant class is Tree cover, Shrubland, and Grassland respectively; (d): all evaluation tiles. Green ($z_t<0$): observed NDVI exceeded prediction. Red ($z_t>0$): observed NDVI fell below prediction. Clipped at $|z_t|=0.5$ for display. See Section~\ref{subsec:geo_strata} for the full formulation.}
  \label{fig:geo_strata}
\end{figure*}

For each evaluation tile~$t$ at the 2022 forecast horizon, we compute a per-tile standardized forecast residual
\begin{equation}
  z_t = \frac{\widehat{\mu}_t - \mu_t}{\sigma_{\mathrm{NDVI}}(t)},
\end{equation}
where $\widehat{\mu}_t$ and $\mu_t$ are the model prediction and observation averaged over the four 2022 seasons and all valid pixels of tile~$t$, and $\sigma_{\mathrm{NDVI}}(t)$ is the temporal standard deviation of seasonal NDVI at tile~$t$ across the 1990 spring--2021 winter input window. A negative $z_t$ marks tiles where observed NDVI exceeded the model's prediction, indicating that 2022 vegetation at that location was greener than the 1990--2021 history would suggest. A positive $z_t$ marks the opposite: observed NDVI fell below the prediction, indicating browner or drier conditions than expected. Figure~\ref{fig:geo_strata} maps $z_t$ across the globe, separated by ESA WorldCover dominant class.

As discussed in the Introduction, life-forms mix spatially outside the contiguous forest and grassland biomes. Published global maps of forests, grasslands, and shrubland or scrub categories overlap across nearly all biomes. The residual maps, as shown in Figure~\ref{fig:geo_strata}, carry the same spatial mixing signature, with residuals coherent at the scale of mixed life-form mosaics rather than individual tiles. Aggregated clumps of residuals appear in all three life-form panels, with a dominant greening trend over Europe in 2022. Contrasting greening and drying clumps appear in Africa, South America, and western North America for both grasses and shrublands. The Saharo-Arabian belt is delimited by a coherent band of drying residuals along its Sahel margin in the grassland panel. The aggregated nature of these results indicates their significance and motivates further investigation over the multi-decadal record.

\section{Discussion}
\label{sec:discussion}

\subsection{Analysis of Key Findings}
\label{subsec:key_findings}

SeasonalViT outperforms all baselines on every evaluation split. The $r^2$ margin over the next-best baseline ranges from 0.6 to 1.2 points across spatial, temporal, and combined shifts. This consistency suggests that the dual-scale temporal design captures genuine structure in NDVI dynamics rather than overfitting to a particular distribution.

The seasonal analysis (Table~\ref{tab:per_season}) sheds light on the source of this performance advantage. Winter is the most challenging season for all methods, yet SeasonalViT achieves its largest improvement in this regime ($r^2$ 0.484 vs.\ 0.438 for ConvLSTM). By contrast, summer and fall exhibit stronger phenological patterns that provide reliable predictive cues even for simpler models. During winter, however, seasonal dynamics become less pronounced, while inter-annual variability plays a more dominant role. SeasonalViT is specifically designed to address this setting through its cross-year pathway, which aggregates observations from the same season across multiple years. This enables the model to capture inter-annual variations while disentangling them from seasonal transitions that single-pathway architectures tend to merge.

The land-cover analysis (Table~\ref{tab:per_landcover}) further supports this interpretation. Tree cover and cropland exhibit the largest absolute reductions in MAE relative to Climatology, by 0.038 and 0.024 NDVI units, respectively. Both classes are characterized by structured inter-annual temporal variability, including growth and disturbance cycles in forests and crop rotation and management practices in agricultural areas, that benefits from explicit long-term temporal modeling. Shrubland achieves the highest $r^2$ (0.767), consistent with its regular seasonal dynamics, which are effectively captured by both temporal pathways. In contrast, bare/sparse vegetation already exhibits a very low MAE (0.014), leaving limited scope for further improvement. Water bodies remain the most challenging class for all methods, reflecting the limited discriminative information provided by NDVI over non-vegetated surfaces.

The horizon analysis in Table~\ref{tab:horizon} characterizes how performance degrades with lead time. The $r^2$ stays in the range 0.52--0.58 across all eight horizons, indicating that spatial pattern fidelity is preserved at two-year leads with a single fine-tuned checkpoint. MAE rises 43\% from $h{=}1$ to $h{=}8$, but RMSE more than doubles (110\%). Degradation is therefore concentrated in the tail of the error distribution rather than affecting typical-case performance. SeasonalViT also maintains the best absolute performance on both OOD-st 2024 splits (Table~\ref{tab:temporal}), so the advantage persists as predictions move further from the input context window.

\subsection{Limitations}
\label{subsec:limitations}

\textbf{Single-Channel Input:} SeasonalViT processes only NDVI, discarding spectral information available in the original Landsat bands. This is a deliberate choice: NDVI can be computed consistently across four Landsat sensors spanning 35 years, whereas raw band values require cross-sensor harmonization that introduces its own errors. Multi-spectral input could improve land cover discrimination and anomaly detection, but would require careful radiometric normalization across sensor eras. It would also substantially increase the computational burden, as encoding all spectral bands across 140 timesteps would significantly raise both memory and computational requirements.

\textbf{Seasonal Temporal Resolution:} Our 90-day compositing windows are appropriate for capturing decadal vegetation trends, but they smooth over sub-seasonal events such as flash droughts, wildfire recovery, or rapid green-up. Applications requiring finer-grained dynamics would need shorter compositing periods, which would increase the number of cloud-contaminated or missing observations.

\textbf{Computational Cost:} Running the Swin-T encoder independently on each of up to 140 timesteps per sample is expensive. This cost limits scalability to higher spatial or temporal resolution. One possible mitigation is to extract spatial features only from recent timesteps and represent older history with compact temporal summaries, thereby avoiding full spatial encoding of the entire archive.

\subsection{Future Work}
\label{subsec:future_work}

\textbf{Seasonal and Trend Separation:} The separation of within-year and across-year attention allows the model to distinguish seasonal transitions from long-term trends without conflating the two. The ablation in Table~\ref{tab:ablation} shows that at a 10-epoch budget the two pathways contribute similarly, with less than 1.3\% MAE difference between cross-season-only and cross-year-only variants. Longer training, larger spatial resolution, or denser temporal sampling may widen this gap and is left for future work. This applies to any task where periodic and trend components coexist at different timescales, such as sea surface temperature, snow cover, or urban heat island monitoring. The dual-scale design could be incorporated into other temporal architectures that currently rely on a single temporal pathway.

\textbf{Delta-Based Forecasting:} Predicting deltas from the most recent same-season observation, not absolute values, provides two practical advantages: it reduces sensitivity to systematic sensor differences across eras, and it anchors predictions to a known reference state. These properties make the approach suitable for change detection and anomaly monitoring tasks, where the deviation from a baseline is the primary quantity of interest. Other forecasting models operating on multi-sensor archives could adopt this strategy to improve robustness to calibration drift.

\textbf{Multi-Modal Integration:} SeasonalViT currently operates on NDVI imagery and geographic coordinates alone. Incorporating meteorological variables (precipitation and temperature), elevation, and soil properties could improve accuracy for anomalous years driven by extreme weather or for regions where topography strongly modulates phenology. These covariates capture drivers of vegetation change that the NDVI signal alone cannot distinguish, and fusing them within the temporal transformer framework is a direct extension.

\textbf{Downstream Ecological Applications:} The temporal embeddings produced by SeasonalViT encode multi-decadal vegetation dynamics at each location. With a fine-tuned prediction head, these representations could serve as input features for downstream tasks such as land degradation monitoring, phenological shift detection, or ecosystem resilience assessment.

\section{Conclusion}
\label{sec:conclusion}

We presented SeasonalViT, a novel transformer architecture for long-term NDVI forecasting from multi-decadal Landsat imagery. The model separates vegetation dynamics into two temporal scales through a dual-scale transformer: a within-year pathway for phenological transitions and an across-year pathway for decadal trends. An observation-anchored decoder predicts deviations from the most recent same-season observation rather than absolute NDVI values. Both components are trained through a two-stage self-supervised pipeline combining masked reconstruction with variable-horizon forecasting.

In addition to the model, we introduced GloSeaN, the first dataset designed for learning multi-decadal vegetation dynamics: 250,000 globally distributed locations with 35 years of seasonal NDVI composites across four Landsat sensor generations. Its global coverage, temporal depth, and cross-sensor consistency provide a public benchmark for long-term vegetation forecasting research.

Benchmarking against eight baselines shows that SeasonalViT achieves the best performance across all evaluation settings, with consistent gains under both spatial and temporal distribution shift. The advantage is largest in winter, where inter-annual variability dominates and single-pathway architectures struggle most. Per-land-cover analysis confirms that gains concentrate in classes with structured inter-annual dynamics, such as tree cover and cropland. An ablation study identifies the observation-anchored decoder as the central design choice, and a horizon sweep shows $r^2$ remains stable from one season to two years of lead time on a single checkpoint. Geographic residual maps further reveal spatially coherent greening and drying patterns aligned with life-form mosaics, indicating ecologically interpretable outputs. Together, SeasonalViT and GloSeaN demonstrate that self-supervised learning over multi-decadal satellite archives can translate decades of observations into reliable vegetation forecasts.

\section*{Acknowledgment}
This work was supported by the Israel Ministry of Innovation, Science and Technology through the provision of computational resources under the ``Tuning for Deserts'' Project.

\bibliographystyle{IEEEtran}
\bibliography{references}

\clearpage
\appendices
\section{Implementation and Computational Details}
\label{app:details}

\begin{figure}[H]
\centering
\includegraphics[width=\columnwidth]{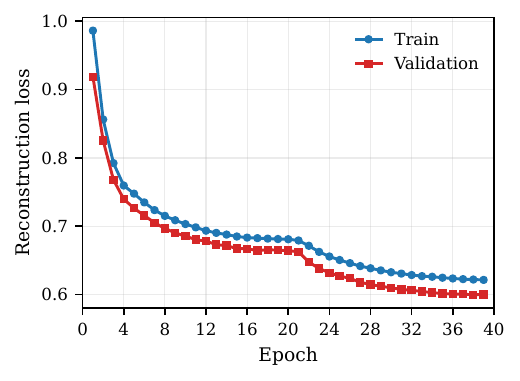}
\caption{Pretraining convergence on the masked NDVI reconstruction objective. Training and validation loss decrease monotonically over 39 epochs.}
\label{fig:convergence_pretrain}
\end{figure}

\begin{figure}[H]
\centering
\includegraphics[width=\columnwidth]{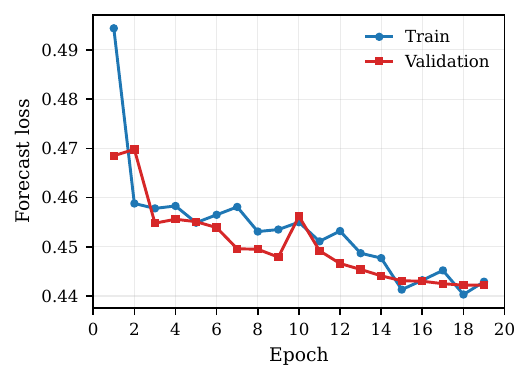}
\caption{Forecasting fine-tuning convergence (target year 2022, frozen spatial encoder). Training and validation loss curves remain tightly coupled and plateau after roughly 15 epochs.}
\label{fig:convergence_finetune}
\end{figure}

SeasonalViT is trained in two stages. The first is a self-supervised pretraining stage in which the encoder learns long-range NDVI representations from 35-year time series via masked reconstruction. The second is a forecasting fine-tuning stage in which an observation-anchored decoder is attached on top of the pretrained encoder and the resulting model is trained to predict NDVI for a target year. The two stages share the same architecture and most optimizer settings, and differ in their training objective, the encoder freezing strategy, and a small number of stage-specific hyperparameters. This appendix lists those settings (Tables~\ref{tab:common} and~\ref{tab:hyperparams}), reports the per-component parameter count of the model (Table~\ref{tab:params}), summarizes its computational cost (Table~\ref{tab:complexity}), and reports the training-time convergence behavior of both stages (Figures~\ref{fig:convergence_pretrain} and~\ref{fig:convergence_finetune}).

\begin{table}[H]
\centering
\caption{Architecture and training settings used identically in both stages.}
\label{tab:common}
\begin{tabular}{ll}
\toprule
Spatial backbone & Swin-T (ImageNet-pretrained) \\
Embedding dim $D$ & 768 \\
Temporal transformer & 6 layers (3 seasonal, 3 trend), 12 heads \\
Decoder & hidden 384, 8 attention-pooling heads \\
Optimizer & AdamW \\
LR schedule & 1 warmup epoch, cosine decay to $10^{-6}$ \\
Mixed precision & bf16 \\
\bottomrule
\end{tabular}
\end{table}

\begin{table}[H]
\centering
\caption{Stage-specific settings. The fine-tuning column corresponds to the 2022 forecasting run reported in Section~\ref{subsec:setup}.}
\label{tab:hyperparams}
\resizebox{\columnwidth}{!}{%
\begin{tabular}{lll}
\toprule
& Pretraining & Fine-tuning \\
\midrule
Objective & Masked NDVI reconstruction & Forecast 2022 NDVI \\
Loss & Normalized MSE & \makecell[l]{Huber + 0.5\,Corr. \\ + 0.2\,$\Delta$-sup.} \\
Frozen components & --- & Spatial encoder \\
Trainable params & 75.6~M & 53.1~M \\
Encoder peak LR & $1{\times}10^{-4}$ & $5{\times}10^{-5}$ \\
Decoder / loc.\ LR & --- & $5{\times}10^{-4}$ \\
Weight decay & 0.05 & 0.01 \\
Per-GPU batch & 32 & 14 \\
Epochs & 40 & 20 \\
Temporal subset & 12 years/sample & full 35 years \\
\bottomrule
\end{tabular}%
}
\end{table}

Table~\ref{tab:params} reports the per-component parameter count of SeasonalViT. The temporal transformer accounts for most of the parameter budget (57.9\%). The Swin-T spatial encoder is the next largest block (34.1\%), and the remaining components contribute less than 8\% combined.

\begin{table}[H]
\centering
\caption{Per-component parameter count for SeasonalViT.}
\label{tab:params}
\begin{tabular}{lrr}
\toprule
Component & Params (M) & Share \\
\midrule
Spatial encoder (Swin-T) & 27.52 & 34.1\% \\
Seasonal positional encoding & 0.72 & 0.9\% \\
Location encoder & 1.23 & 1.5\% \\
Dual-scale temporal transformer & 46.66 & 57.9\% \\
Observation-anchored decoder & 4.52 & 5.6\% \\
\midrule
\textbf{Total} & \textbf{80.65} & 100.0\% \\
\bottomrule
\end{tabular}
\end{table}

Table~\ref{tab:complexity} summarizes the model's compute cost. A single forward pass requires 1,419.7~GFLOPs at the training input shape ($T{=}136$ timesteps, $256{\times}256$), measured with \texttt{fvcore}. The 40-epoch pretraining stage took 79.6 wall-clock hours on 2$\times$ NVIDIA L40S GPUs and the 20-epoch forecasting fine-tune took 31.7 wall-clock hours, corresponding to 159.2 and 63.4 GPU-hours respectively. The training environment was PyTorch~2.6 with CUDA~12.4.

\begin{table}[H]
\centering
\caption{Computational cost of SeasonalViT.}
\label{tab:complexity}
\begin{tabular}{ll}
\toprule
Forward-pass FLOPs & 1,419.7~G \\
Pretraining wall-clock & 79.6 h (159.2 GPU-h) \\
Pretraining throughput & 7.5 samples/s \\
Fine-tuning wall-clock & 31.7 h (63.4 GPU-h) \\
Fine-tuning throughput & 5.7 samples/s \\
Hardware & 2$\times$ NVIDIA L40S (46~GB) \\
\bottomrule
\end{tabular}
\end{table}

Figures~\ref{fig:convergence_pretrain} and~\ref{fig:convergence_finetune} report the per-epoch training and validation loss for the two stages. Pretraining loss decreases monotonically over 39 epochs, with training and validation curves remaining tightly coupled throughout. Forecasting fine-tuning converges in roughly 15 epochs, after which the validation loss plateaus and tracks the training loss closely.

\section{Dataset Characterization}
\label{app:dataset_characterization}

This appendix provides per-stratum statistics for two distinct audits of GloSeaN: a \emph{missing-data profile} of the 200{,}000 retained tiles after cloud masking and 90-day median compositing (Section~\ref{app:b_nodata}), and a \emph{split-balance audit} comparing the climate and land-cover composition of Pool~A (training, validation, and temporal evaluation; 177{,}523 locations) and Pool~B (spatial and spatio-temporal evaluation; 22{,}477 locations; Section~\ref{app:b_split}).

\subsection{Missing-Data Profile}
\label{app:b_nodata}

We aggregate per-pixel NoData fractions over the full 28~M (tile, year-season) observation set along two complementary axes: residual missingness in space (Table~\ref{tab:nodata_koppen_season}, by K\"oppen-Geiger climate~\cite{beck2018koppen} and season) and in time (Table~\ref{tab:nodata_era}, by sensor era). Tiles whose center falls on water (${\sim}12\%$ of GloSeaN, mostly the Permanent Water class of Section~\ref{subsec:landcover}) are not classifiable by the Beck land-only raster and are excluded from the K\"oppen breakdowns of Tables~\ref{tab:nodata_koppen_season} and~\ref{tab:split_koppen}.

\begin{table}[H]
\centering
\caption{Mean per-band NoData fraction by K\"oppen-Geiger major class $\times$ season, computed via majority pixel lookup over each tile's footprint.}
\label{tab:nodata_koppen_season}
\begin{tabular}{lcccc}
\toprule
Zone & Spring & Summer & Fall & Winter \\
\midrule
A (Tropical)        & 16.4\% & 22.3\% & 18.4\% & 15.5\% \\
B (Arid)            &  5.2\% &  6.5\% & 4.7\% & 6.6\% \\
C (Temperate)       &  4.3\% &  4.4\% & 3.4\% & 6.0\% \\
D (Continental)     &  2.0\% &  1.3\% & 1.0\% & 7.4\% \\
E (Polar)           &  3.8\% &  1.8\% & 1.0\% & 3.1\% \\
\bottomrule
\end{tabular}
\end{table}

\begin{table}[H]
\centering
\caption{Mean per-band NoData fraction by sensor era. The 90-day median absorbs most L7 SLC-stripe artifacts.}
\label{tab:nodata_era}
\begin{tabular}{lll}
\toprule
Era & Active sensors & Mean NoData \\
\midrule
1990--1998 & L5 only                  & 18.0\% \\
1999--2002 & L5 + healthy L7          &  4.9\% \\
2003--2012 & L5 + SLC-failed L7       &  5.6\% \\
2012--2013 & L7 only (transition)     &  0.8\% \\
2013--2021 & L8 + SLC-failed L7       &  0.2\% \\
2022--2024 & L8 + L9                  & 0.1\% \\
\bottomrule
\end{tabular}
\end{table}

\subsection{Split Balance: Pool~A vs Pool~B}
\label{app:b_split}

Pool~A (training, validation, and temporal evaluation) and Pool~B (spatial and spatio-temporal evaluation) are formed by allocating whole $K$-means blocks rather than by stratified sampling (Section~\ref{subsec:splits}). Tables~\ref{tab:split_koppen} and~\ref{tab:split_landcover} report the resulting climate and land-cover composition. Pool~B is over-allocated to Arid (K\"oppen~B) and Shrubland and under-allocated to Continental (K\"oppen~D), reflecting a single block-allocation draw.

\begin{table}[H]
\centering
\caption{K\"oppen-Geiger composition (water-body tiles excluded).}
\label{tab:split_koppen}
\begin{tabular}{lrrr}
\toprule
Zone & Pool A & Pool B & $\Delta$pp \\
\midrule
A (Tropical)        &  9.4\% & 19.2\% & $+9.8$  \\
B (Arid)            & 48.6\% & 61.8\% & $+13.1$ \\
C (Temperate)       & 20.6\% &  8.8\% & $-11.8$ \\
D (Continental)     &  8.6\% &  0.08\% & $-8.52$ \\
E (Polar)           &  0.3\% &  0.2\% & $-0.1$  \\
\bottomrule
\end{tabular}
\end{table}

\begin{table}[H]
\centering
\caption{ESA WorldCover composition.}
\label{tab:split_landcover}
\begin{tabular}{lrrr}
\toprule
Class & Pool A & Pool B & $\Delta$pp \\
\midrule
Bare/sparse        & 23.5\% & 20.0\%       & $-3.5$  \\
Grassland          & 22.7\% & 19.5\%       & $-3.2$  \\
Cropland           & 20.3\% & 20.8\%       & $+0.5$  \\
Tree cover         & 14.6\% & 13.6\%       & $-1.0$  \\
Permanent water    & 10.3\% &  7.1\%       & $-3.2$  \\
Shrubland          &  7.6\% & 18.6\% & $+10.9$ \\
Herbaceous wetland &  0.72\% &  0.19\%     & $-0.53$ \\
Built-up           &  0.22\% &  0.10\%     & $-0.12$ \\
\bottomrule
\end{tabular}
\end{table}

\section{Stratified Forecast Performance}
\label{app:stratified_performance}

This appendix reports per-tile MAE, RMSE, and \rev{bias} on the OOD-s 2022 split, stratified along three axes: latitude band, climatic region (K\"oppen-Geiger major class~\cite{beck2018koppen}), and cloud-contamination regime. All metrics are per-tile means averaged over the four 2022 target seasons.

\subsection{Latitude Bands}
\label{app:strata_latitude}

Table~\ref{tab:strata_latitude} reports performance binned by signed latitude. The northern mid-latitude band $(30^{\circ}, 55^{\circ}]$ is the cleanest (MAE~0.028); the southern temperate band $(-55^{\circ}, -30^{\circ}]$ is the hardest (MAE~0.095). \rev{Bias stays below 0.056 across all bands, smaller than the band MAE in every case.}

\begin{table}[H]
\centering
\caption{Per-tile performance on OOD-s 2022 stratified by signed latitude band. Metrics are tile means over the four 2022 target seasons.}
\label{tab:strata_latitude}
\renewcommand{\arraystretch}{1.15}
\setlength{\tabcolsep}{6pt}
\begin{tabular}{l rrr}
\toprule
Latitude band ($^{\circ}$) & MAE $\downarrow$ & RMSE $\downarrow$ & \rev{Bias $\downarrow$} \\
\midrule
$(-55,-30]$ & 0.0952 & 0.1775 & \rev{0.0555} \\
$(-30,-15]$ & 0.0392 & 0.0483 & \rev{0.0319} \\
$(-15,0]$ & 0.0670 & 0.0852 & \rev{0.0453} \\
$(0,15]$ & 0.0535 & 0.0993 & \rev{0.0308} \\
$(15,30]$ & 0.0821 & 0.1595 & \rev{0.0474} \\
$(30,55]$ & 0.0282 & 0.0346 & \rev{0.0227} \\
\bottomrule
\end{tabular}
\end{table}

\subsection{Climatic Regions}
\label{app:strata_koppen}

Table~\ref{tab:strata_koppen} reports performance binned by K\"oppen-Geiger major class, using the same Beck land-only raster as the missing-data audit (Table~\ref{tab:nodata_koppen_season}). Tiles whose center falls on water or outside the land raster are excluded; Continental (D) and Polar (E) are under-sampled in OOD-s and are reported for completeness only. Among the well-populated classes, Arid (B) is the easiest stratum (MAE~0.037), consistent with the low NDVI variability of hyper-arid and arid B-class tiles that dominate the stratum. Tropical (A) and Temperate (C) carry similar difficulty (MAE 0.054 and 0.062), consistent with high inter-annual NDVI variability in both groups.

\begin{table}[H]
\centering
\caption{Per-tile performance on OOD-s 2022 stratified by K\"oppen-Geiger major class. Tiles whose center falls on water or outside the land-only Beck raster are excluded.}
\label{tab:strata_koppen}
\renewcommand{\arraystretch}{1.15}
\setlength{\tabcolsep}{6pt}
\begin{tabular}{l rrr}
\toprule
K\"oppen class & MAE $\downarrow$ & RMSE $\downarrow$ & \rev{Bias $\downarrow$} \\
\midrule
A (Tropical)    & 0.0538 & 0.0720 & \rev{0.0345} \\
B (Arid)        & 0.0372 & 0.0471 & \rev{0.0284} \\
C (Temperate)   & 0.0622 & 0.0838 & \rev{0.0427} \\
D (Continental) & 0.0229 & 0.0374 & \rev{0.0154} \\
E (Polar)       & 0.0198 & 0.0304 & \rev{0.0124} \\
\bottomrule
\end{tabular}
\end{table}

\subsection{Cloud-Contamination Regime}
\label{app:strata_cloud}

Table~\ref{tab:strata_cloud} bins tiles into three equal-sized cloud-contamination bins by their input-window NoData fraction (1990 spring through 2021 winter), and tests how input-window data availability propagates to forecast error. MAE rises 29\% from the cleanest to the cloudiest bin (0.059 to 0.076); RMSE rises 2.2$\times$ over the same range (0.082 to 0.182). The widening MAE--RMSE gap indicates that cloud contamination expands the high-error tail more strongly than it shifts the typical-case error. \rev{Bias stays in the range 0.037--0.045 across all three bins, far smaller than the change in RMSE. The cloud effect therefore appears as growing error magnitude rather than a change in systematic offset.} This pattern is consistent with the role of the 90-day median compositing pipeline (Section~\ref{subsec:preprocessing}), which absorbs typical cloud contamination but cannot fully compensate for chronically cloud-contaminated locations.

\begin{table}[H]
\centering
\caption{Per-tile performance on OOD-s 2022 stratified by cloud-contamination bin, defined as equal-sized bins over the input-window NoData fraction. Reflects historical cloud contamination across the 1990--2021 input window.}
\label{tab:strata_cloud}
\renewcommand{\arraystretch}{1.15}
\setlength{\tabcolsep}{6pt}
\begin{tabular}{l rrr}
\toprule
Cloud-contamination bin & MAE $\downarrow$ & RMSE $\downarrow$ & \rev{Bias $\downarrow$} \\
\midrule
Low (cleanest)    & 0.0587 & 0.0821 & \rev{0.0410} \\
Medium            & 0.0736 & 0.1252 & \rev{0.0445} \\
High (cloudiest)  & 0.0759 & 0.1823 & \rev{0.0374} \\
\bottomrule
\end{tabular}
\end{table}

\end{document}